%% file: main.tex
\documentclass[11pt]{article}

\usepackage[letterpaper,margin=1in]{geometry}

\usepackage[round]{natbib}
\input{macros}
\hypersetup{colorlinks=true,linkcolor=blue!60!black,citecolor=blue!60!black,urlcolor=blue!60!black}

\title{A-PIKS: Active Learning for Physics-Informed Kernel Methods}

\author{%
  Hubert Leroux\textsuperscript{1,2} \and
  Luc Brogat-Motte\textsuperscript{3} \and
  Joachim Bona-Pellissier\textsuperscript{1} \and
  Lorenzo Rosasco\textsuperscript{1,3}\\[1ex]
  {\small \textsuperscript{1}MaLGa Center, DIBRIS, Università degli Studi di Genova, Genoa, Italy}\\
  {\small \textsuperscript{2}École Polytechnique, Palaiseau, France}\\
  {\small \textsuperscript{3}SAIL Unit, Istituto Italiano di Tecnologia, Genoa, Italy}
}

\date{}

\begin{document}

\maketitle

\begin{abstract}
We study active learning of an unknown function that satisfies a known linear differential equation. How can the equation guide where to observe function values? Can the equation reduce the number of value observations needed for a given prediction accuracy, and by how much? We consider physics-informed kernel methods (PIKS), which combine value observations with observations of a linear differential operator applied to the function. We propose A-PIKS, a two-phase greedy algorithm that selects points with the highest uncertainty. The first phase collects differential observations until differential uncertainty falls below a prescribed threshold. The second selects value observations using the differential data until value uncertainty falls below a prescribed threshold. In the noiseless setting, we prove finite termination. Under a reconstruction assumption, we derive bounds that quantify how both observation budgets reduce prediction uncertainty throughout the domain. For a fixed number of value observations, the bound eventually saturates as the number of differential observations increases. Explicit rates for periodic Sobolev kernels and numerical experiments illustrate these results. An incremental implementation reduces the computational cost of greedy sampling.
\end{abstract}

\input{sections/01_introduction}
\input{sections/02_background}
\input{sections/03_method}
\input{sections/04_theory}
\input{sections/05_numerical}
\input{sections/conclusion}

\section*{Acknowledgements}
This material is based upon work supported by the European Commission (Horizon Europe grant ELIAS 101120237) and the Ministry of Education, University and Research (FARE grant ML4IP R205T7J2KP). The authors thank Florentin Acker for insightful discussions.

\bibliography{refs.bib}

\clearpage
\appendix
\input{appendix/A_proofs}
\input{appendix/C_implementation}
\input{appendix/D_additional_figures}
\input{appendix/E_baselines}

\end{document}

%% file: macros.tex
\usepackage{amssymb}
\usepackage{amsthm}
\usepackage{mathtools}
\usepackage{booktabs}
\usepackage{enumitem}
\usepackage{graphicx}
\usepackage{xcolor}
\usepackage{microtype}
\usepackage{bm}
\usepackage{tikz}
\usepackage{pgfplots}
\pgfplotsset{compat=1.18}
\usetikzlibrary{calc}
\usepackage{algorithm}
\usepackage{algpseudocode}
\usepackage{hyperref}
\usepackage{cleveref}

\theoremstyle{plain}
\newtheorem{theoreminner}{Theorem}[section]
\newtheorem{lemmainner}[theoreminner]{Lemma}
\newtheorem{corollaryinner}[theoreminner]{Corollary}
\newtheorem{propositioninner}[theoreminner]{Proposition}

\theoremstyle{definition}
\newtheorem{definitioninner}{Definition}[section]
\newtheorem{assumptioninner}{Assumption}[section]
\newtheorem{exampleinner}{Example}[section]

\theoremstyle{remark}
\newtheorem{remark}{Remark}[section]

\newenvironment{theorem}[1][]
  {\begin{theoreminner}[#1]}
  {\end{theoreminner}}
\newenvironment{lemma}[1][]
  {\begin{lemmainner}[#1]}
  {\end{lemmainner}}
\newenvironment{corollary}[1][]
  {\begin{corollaryinner}[#1]}
  {\end{corollaryinner}}
\newenvironment{proposition}[1][]
  {\begin{propositioninner}[#1]}
  {\end{propositioninner}}
\newenvironment{definition}[1][]
  {\begin{definitioninner}[#1]}
  {\end{definitioninner}}
\newenvironment{assumption}[1][]
  {\begin{assumptioninner}[#1]}
  {\end{assumptioninner}}

\newcommand{\Hh}{\mathcal{H}}

\newcommand{\R}{\mathbb{R}}

\newcommand{\ipH}[2]{\langle #1,#2\rangle_{\Hh}}
\newcommand{\norm}[1]{\left\lVert #1\right\rVert}
\newcommand{\normH}[1]{\left\lVert #1\right\rVert_{\Hh}}

\newcommand{\cH}{\mathcal{H}}

\newcommand{\cD}{\mathcal{D}}

\newcommand{\uhat}{\widehat{u}_\lambda}
\newcommand{\ustar}{u^\star}

\providecommand{\restriction}{\mathord{\upharpoonright}}

\newcommand{\cV}{\mathcal{V}}

\newcommand{\phD}{\phi^{\cD}}
\newcommand{\Sig}{\Sigma}
\newcommand{\Ker}{\ker}

\DeclareMathOperator*{\argmin}{arg\,min}
\DeclareMathOperator*{\argmax}{arg\,max}

\newcommand{\Vsym}{\cV}
\newcommand{\SigV}[1][n]{\widehat\Sig_{#1}^{\Vsym}}
\newcommand{\SigD}[1][m]{\widehat\Sig_{#1}^{\cD}}
\newcommand{\SigDt}[1][m]{\widetilde\Sig_{#1}^{\cD}}

\crefname{lemmainner}{Lemma}{Lemmas}
\Crefname{lemmainner}{Lemma}{Lemmas}
\crefname{theoreminner}{Theorem}{Theorems}
\Crefname{theoreminner}{Theorem}{Theorems}
\crefname{corollaryinner}{Corollary}{Corollaries}
\Crefname{corollaryinner}{Corollary}{Corollaries}
\crefname{propositioninner}{Proposition}{Propositions}
\Crefname{propositioninner}{Proposition}{Propositions}
\crefname{definitioninner}{Definition}{Definitions}
\Crefname{definitioninner}{Definition}{Definitions}
\crefname{assumptioninner}{Assumption}{Assumptions}
\Crefname{assumptioninner}{Assumption}{Assumptions}
\crefname{remark}{Remark}{Remarks}
\Crefname{remark}{Remark}{Remarks}
\crefname{algorithm}{Algorithm}{Algorithms}
\Crefname{algorithm}{Algorithm}{Algorithms}

%% file: sections/01_introduction.tex
\section{Introduction}
\label{sec:introduction}

Reconstructing an unknown function $\ustar$ from a finite number of observations is a standard problem in supervised learning. When observations are costly, active learning chooses the sampling locations that maximize the information provided by each data point~\citep{settles2009active}. In many scientific applications, value observations $y_i=\ustar(x_i)$ can be complemented by differential observations $d_j=\cD\ustar(z_j)$, where $\cD$ is a known differential operator, either because derivatives can be measured or because $\ustar$ satisfies a known differential equation~\citep{karniadakis2021physics}. For instance, force fields in molecular dynamics are learned from energies and their gradients~\citep{chmiela2017machine,deringer2021gaussian}, and in cardiac electrophysiology, sparse measurements of activation times are combined with the PDE they satisfy~\citep{sahli2020physics}. Active learning must then account for differential observations: they change where it is best to sample value observations, and their own locations must be chosen as well. Differential observations cannot, however, replace value observations: gradients determine the energy only up to an additive constant~\citep{chmiela2017machine}, and more generally $\cD\ustar$ carries no information on the component of $\ustar$ in the null space of $\cD$. This raises the question of how to design active learning schemes that select both types of observations, and of how much each type contributes.

We study this question for linear differential operators $\cD$ and physics-informed kernel methods (PIKS)~\citep{bona2026piks}, where the estimator is chosen in a reproducing kernel Hilbert space (RKHS) $\cH$.

Our contributions are as follows:
\begin{enumerate}[label=(\roman*),leftmargin=2.4em]

  \item We introduce A-PIKS, a two-phase active learning method for PIKS. To define
its acquisition rules, we derive computable pointwise uncertainty certificates
for value and differential predictions. A-PIKS first selects differential
observations until their uncertainty falls below a prescribed tolerance, then
selects value observations analogously and fits PIKS on the selected data. We
also give an efficient incremental implementation reducing the cumulative
sampling cost from cubic to quadratic; it corresponds to the Newton-basis
or pivoted-Cholesky recursion of $P$-greedy
interpolation~\citep{de2005near,pazouki2011bases}.

\item We prove a finite-sample convergence theorem for A-PIKS in the
noiseless setting. The theorem guarantees that both phases terminate after
finitely many queries for any positive stopping tolerances. If $m$ and $n$
are the resulting numbers of differential and value observations, then
\(
  \sup_x|\uhat(x)-\ustar(x)|^2
  \lesssim
    n^{\alpha_{\Ker}-1}\log n+
    m^{\alpha_{\cD}-1}\log m,
\)
where $\alpha_{\cD},\alpha_{\Ker}\in[0,1)$ are the information-gain
exponents associated with the differential kernel and the restriction to
$\Ker\cD$, respectively. The bound reveals a saturation phenomenon and
identifies the regime in which further differential observations no longer
improve the leading-order value rate. We also give an explicit example in
which these exponents are computed in closed form. The proof splits the
value uncertainty along $\Ker\cD\oplus(\Ker\cD)^\perp$, in the spirit of the
capacity decomposition of PIKS~\citep{brogat2026fast}, but in the uniform norm
rather than in $L^2$. To our knowledge, these are the first guarantees that
separate the value and differential budgets in active acquisition, with value
queries allowed throughout the domain.

\item Numerical experiments illustrate the predicted convergence rates and
saturation effect, and a comparison with non-adaptive designs at equal
budgets isolates the effect of the selection rule (\Cref{app:baselines}). 
\end{enumerate}

\paragraph{Physics-informed models.}
Injecting physical knowledge into a statistical estimator is a way to mobilise additional information that is readily available or cheaper to obtain than classical labels. For example, a differential equation with a known source term provides values of $\cD\ustar$; direct derivative measurements provide another source of such data. Learning jointly from function values and differential information has roots in \emph{Hermite-Birkhoff} interpolation, studied in a statistical setting at least since \citet{kimeldorf1971some} and more recently revisited in machine
learning as Sobolev training~\citep{czarnecki2017sobolev} and physics-informed learning~\citep{raissi2019physics}. Differential penalties of the form $\int(\cD u)^2$ are also standard in spline smoothing~\citep{wahba1990spline}, inverse problems~\citep{engl1996regularization} and
learning~\citep{poggio1990regularization}. 
Boundary-value problems with Dirichlet conditions are another important example: the boundary conditions provide value data, while the PDE provides differential data. Kernel collocation methods for PDEs date back to the unsymmetric method of~\citet{kansa1990multiquadrics} and to symmetric collocation~\citep{wu1992hermite,fasshauer1997solving,franke1998solving}. Their Gaussian-process
counterpart, which conditions a GP on linear-operator observations~\citep{graepel2003solving,raissi2017machine}, has been developed into a Bayesian framework for numerical approximation~\citep{owhadi2015bayesian} and for solving
nonlinear PDEs with error guarantees~\citep{chen2021solving,batlle2025error}.
From a statistical learning perspective, \citet{doumeche2024physics,doumeche2025physics} and \citet{brogat2026fast} show that incorporating a linear PDE term in the kernel regression loss yields accelerated rates. In particular, \citet{brogat2026fast} show that the rates saturate in the number of differential observations because of the component of the target in the null space of $\cD$.

\paragraph{Active learning.}
Experimental
design~\citep{chaloner1995bayesian}, sensor
placement~\citep{krause2008near} and active learning~\citep{settles2009active} all address where to acquire informative observations. For kernel and Gaussian-process models, a standard answer is
to sample where the predictive variance is largest. This greedy rule is near-optimal for information gain~\citep{srinivas2010gaussian} and, in kernel interpolation, coincides with the $P$-greedy algorithm~\citep{de2005near}, whose convergence rates are well understood~\citep{santin2017convergence,wenzel2021novel}. 
When the target is governed by a PDE, measurement selection can exploit a fixed physics model, as in experimental design for inverse problems~\citep{alexanderian2021optimal,hemachandra2025pied}, state estimation with reduced models~\citep{binev2018greedy} or physics-informed GP regression~\citep{zhang2022pagp}. The PDE then shapes which value observations are informative, but differential data are not themselves selected.
A complementary line of work selects differential data by adapting the
collocation points where the PDE is enforced. Kernel methods use greedy or residual-based selection~\citep{hon2003adaptive,driscoll2007adaptive}, with convergence rates for PDE-greedy
schemes~\citep{wenzel2025adaptive,haasdonk2026refined}; PINNs use
residual-based adaptive sampling~\citep{wu2023comprehensive}. Closer to our regression setting, APIK~\citep{chen2022apik} selects PDE points to reduce predictive uncertainty while keeping the measurement data fixed.
Selecting both value and differential data brings these perspectives together. PINNACLE~\citep{lau2024pinnacle} jointly selects collocation and experimental points for PINNs, with a generalisation bound for its NTK-based criterion. PDE-greedy schemes select boundary values and interior differential functionals with a tuned weight, and their analysis assumes a well-posed boundary-value problem, whose boundary data resolve the ambiguity left by $\cD$~\citep{wenzel2025adaptive}. In A-PIKS, this ambiguity (the component of the target in $\Ker\cD$) is resolved by value observations acquired anywhere in the domain, and our noiseless rates separate the two budgets, showing when differential observations saturate.

\paragraph{Outline.}
\Cref{sec:background} recalls kernel ridge regression, its uncertainty,
kernel active learning, the information gain and physics-informed kernel methods (PIKS).
\Cref{sec:method} introduces the PIKS uncertainties and the two-phase greedy
algorithm. \Cref{sec:main-results} carries out the theoretical analysis:
assumptions, physics-phase rate, and value-phase rate.
\Cref{sec:numerical} reports numerical experiments.
Full proofs and implementation details are deferred to the appendices.

%% file: sections/02_background.tex
\section{Background}
\label{sec:background}

This section recalls the main ingredients used throughout: kernel ridge
regression and its uncertainty (\Cref{sec:background-krr}), greedy active
learning (\Cref{sec:background-active-krr}), and physics-informed KRR
(\Cref{sec:background-piks}).

\subsection{Kernel ridge regression (KRR)}
\label{sec:background-krr}

\paragraph{Reproducing kernel Hilbert space.}
A reproducing kernel Hilbert space (RKHS) $\cH$ over $\Omega$ is a Hilbert space of functions $\Omega \to \mathbb{R}$ in which point evaluation is continuous. By the Riesz
representation theorem, for each $x\in\Omega$, there exists a representer
$\phi(x)\in\cH$ such that $u(x)=\ipH{u}{\phi(x)}$. The reproducing kernel is
defined by $k(x,x')=\ipH{\phi(x)}{\phi(x')}$, so that
$\phi(x)=k(x,\cdot)$. We denote by $\normH{\cdot}$ the norm on $\cH$, by $I$ the identity operator,
and use $(\phi\otimes\psi)h:=\ipH{\psi}{h}\phi$.

\paragraph{KRR estimator.}
Given observations $\{(x_i,y_i)\}_{i=1}^n$, kernel ridge regression estimates a
target $\ustar\in\cH$ as
\begin{equation}
\label{eq:krr-objective}
  \uhat
  :=
  \argmin_{u\in\cH}
  \sum_{i=1}^n
  \bigl(u(x_i)-y_i\bigr)^2
  +\lambda\normH{u}^2 ,
\end{equation}
where $\lambda>0$ is the ridge regularisation parameter. Writing
$\widehat\Sig_n:=\sum_{i=1}^n\phi(x_i)\otimes\phi(x_i)$, the solution satisfies
$\uhat=(\widehat\Sig_n+\lambda I)^{-1}\sum_i y_i\phi(x_i)$. Equivalently, with
$K_n=(k(x_i,x_j))_{i,j=1}^n$, one has
$\uhat=\sum_i\alpha_i\phi(x_i)$ with
$\alpha=(K_n+\lambda I)^{-1}y$~\citep{scholkopf2001generalized,caponnetto2007optimal}.

\paragraph{KRR uncertainty.}
The KRR estimator admits the pointwise uncertainty measure
\begin{equation}
\label{eq:krr-power}
  \sigma_n^2(x)
  :=
  k(x,x)-k_x^\top(K_n+\lambda I)^{-1}k_x ,
\end{equation}
where $k_x=(k(x,x_i))_{i=1}^n$. Equivalently,
$\sigma_n^2(x)
=\lambda\ipH{\phi(x)}{(\widehat\Sig_n+\lambda I)^{-1}\phi(x)}$.
In interpolation ($\lambda\to0$), this is the square of the classical
\emph{power function}~\citep{wendland2004scattered}; for $\lambda>0$, it is the predictive posterior variance of the associated Gaussian
process~\citep{rasmussen2006gaussian}. Under the noiseless observation model, with $y_i=\ustar(x_i)$ and $\ustar\in\cH$, this uncertainty directly controls the reconstruction error: $|\uhat(x)-\ustar(x)|\leq\normH{\ustar}\sigma_n(x)$. Indeed, noiseless observations give $\uhat-\ustar=-\lambda(\widehat\Sig_n+\lambda I)^{-1}\ustar$, and the bound follows by evaluation at $x$ and Cauchy-Schwarz.

\subsection{Active KRR}
\label{sec:background-active-krr}

\paragraph{Greedy sampling.}
Since $\sigma_n$ controls the pointwise error, a natural active learning rule is
to query the point of maximal current uncertainty,
\begin{equation}
\label{eq:krr-greedy}
  x_{n+1}\in\argmax_{x\in\Omega}\sigma_n(x).
\end{equation}
In the interpolation literature, this is the $P$-greedy rule. Target-dependent variants include $f$- and $f/P$-greedy. \citet{santin2021kernel} give a unified treatment.

\paragraph{Information gain.}
A useful quantity for analysing the convergence of greedy uncertainty sampling is the
information gain~\citep{srinivas2010gaussian,calandriello2017second}, whose growth is controlled by the eigendecay of the kernel~\citep{vakili2021information}. For a positive semidefinite finite-rank
matrix or operator $G$, define
$\gamma(G,\lambda):=\log\det(I+G/\lambda)$. For $n$ selected points,
\begin{equation}
\label{eq:info-gain-def}
  \gamma(\widehat\Sig_n,\lambda)
  =
  \log\det\!\Bigl(I+\tfrac{1}{\lambda}\widehat\Sig_n\Bigr)
  =
  \log\det\!\Bigl(I+\tfrac{1}{\lambda}K_n\Bigr),
\end{equation}
where the last equality follows from Sylvester's identity.

\subsection{Physics-informed KRR (PIKS)}
\label{sec:background-piks}

\paragraph{Differential observations.}
In addition to value observations $\{(x_i,y_i)\}_{i=1}^n$, differential
observations $\{(z_j,d_j)\}_{j=1}^m$ can be available, with
$y_i=\ustar(x_i)$ and $d_j=\cD \ustar(z_j)$ in the noiseless setting.
Here $\cD$ is a linear differential operator of finite order.

\paragraph{Differential representers.} Assume that the kernel is regular enough
that $\cD$ can be applied to its first argument and that
$\cD_1k(z,\cdot)\in\cH$ for every $z\in\Omega$, where $\cD_1$ denotes the action
of $\cD$ on the first argument of $k$~\citep{bona2026piks,brogat2026fast}. Then $u\mapsto \cD u(z)$ is a continuous linear functional on $\cH$, with Riesz representer
$\phi^\cD(z):=\cD_1k(z,\cdot)$, and
\begin{equation}
\label{eq:derivative-representer}
  \cD u(z)=\ipH{u}{\phD(z)} .
\end{equation}

\paragraph{PIKS estimator.}
PIKS fits value and differential observations
jointly through
\begin{equation}
\label{eq:piks-objective}
\begin{aligned}
  \uhat := \argmin_{u\in\cH}\;
  &\sum_{i=1}^n \bigl(u(x_i)-y_i\bigr)^2 \\
  &+\omega\sum_{j=1}^m \bigl(\cD u(z_j)-d_j\bigr)^2
  +\lambda\normH{u}^2 .
\end{aligned}
\end{equation}
Here $\omega>0$ weights the physics observations. Writing
$\SigV:=\sum_i\phi(x_i)\otimes\phi(x_i)$,
$\SigD:=\sum_j\phD(z_j)\otimes\phD(z_j)$ and its weighted version
$\SigDt:=\omega\,\SigD$, the joint
covariance is $\widehat\Sig_{n,m}:=\SigV+\SigDt$. With this
notation, the estimator has the same operator form as KRR, with $\widehat\Sig_n$
replaced by $\widehat\Sig_{n,m}$. As in KRR, it can equivalently be computed from
the corresponding augmented Gram matrix~\citep{brogat2026fast}.

%% file: sections/03_method.tex
\section{Proposed Method}
\label{sec:method}

This section introduces active PIKS (A-PIKS). We first derive pointwise
uncertainty certificates for the value and differential predictions of the
PIKS estimator (\Cref{subsec:piks-unc}), then use them to define a two-phase
greedy acquisition rule (\Cref{subsec:two-phase}). We finally describe an
efficient implementation (\Cref{subsec:efficient-implementation}).

\subsection{PIKS uncertainties}
\label{subsec:piks-unc}

The KRR uncertainty measure of \Cref{sec:background-krr} controls the pointwise reconstruction error. We extend this measure to the PIKS estimator, deriving separate pointwise uncertainty bounds for value and differential predictions.

\begin{figure}[t]
\centering
\includegraphics[width=0.55\linewidth]{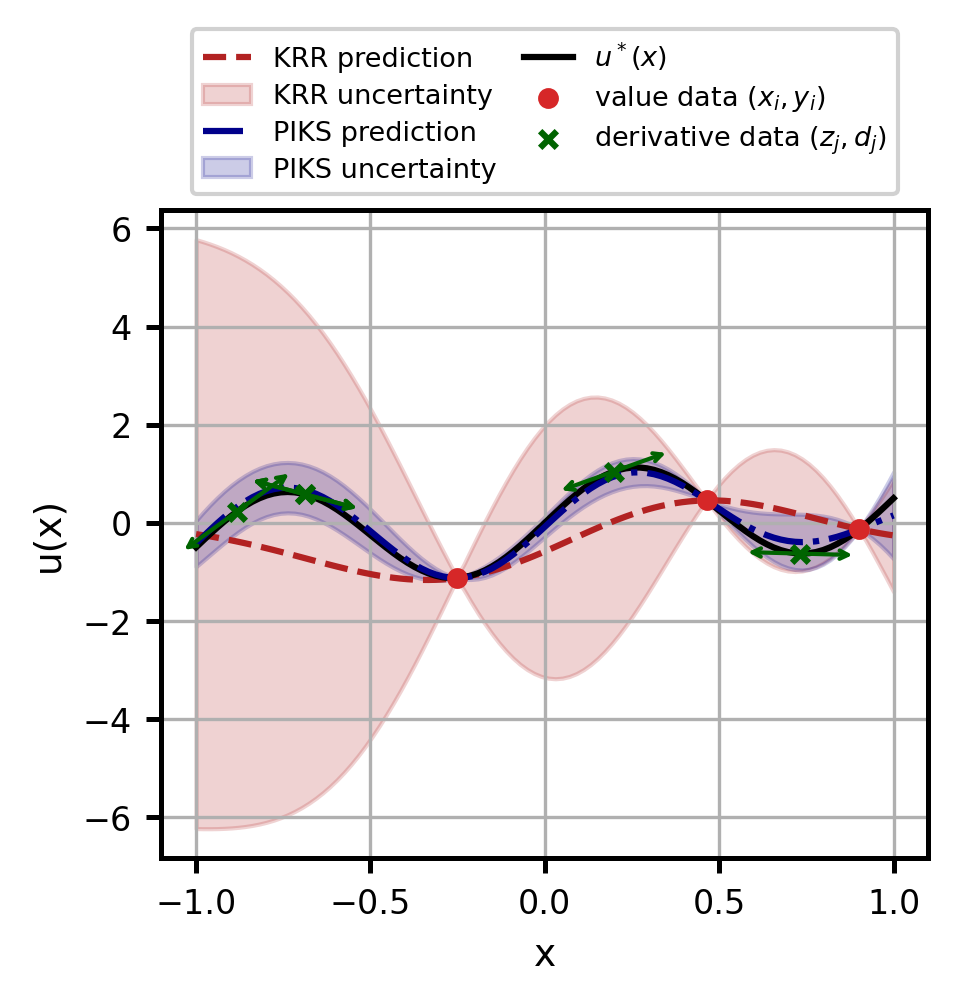}
\caption{KRR \emph{vs.}\ PIKS with the same value budget. Adding physics
observations shrinks the uncertainty band and improves the estimate.
The target is $\sin(2\pi x)+x/2$; hyperparameters are 
chosen via cross-validation.}
\label{fig:piks-vs-krr}

\end{figure}

\begin{proposition}[PIKS pointwise error bounds]
\label{prop:pw-bounds} Under the noiseless observation model, with $\ustar\in\cH$, for every
$x,z\in\Omega$,
\begin{align}
  \lvert\uhat(x)-\ustar(x)\rvert
  &\leq \normH{\ustar}\,\sigma_V(x),
  \label{eq:pw-value}\\
  \lvert\cD \uhat(z)-\cD \ustar(z)\rvert
  &\leq \normH{\ustar}\,\sigma_{\cD}(z),
  \label{eq:pw-phys}
\end{align}
where
\begin{align}
  \sigma_V^2(x)
  &:=\lambda\,
  \lVert(\widehat\Sig_{n,m}+\lambda I)^{-1/2}\phi(x)\rVert_{\cH}^2,
  \label{eq:sigma-value}\\
  \sigma_{\cD}^2(z)
  &:=\lambda\,
  \lVert(\widehat\Sig_{n,m}+\lambda I)^{-1/2}\phD(z)\rVert_{\cH}^2.
  \label{eq:sigma-phys}
\end{align}
\end{proposition}
\begin{proof}[Proof sketch]
In the noiseless setting,
$\uhat-\ustar=-\lambda(\widehat\Sig_{n,m}+\lambda I)^{-1}\ustar$.
Evaluating this identity against $\phi(x)$ and $\phD(z)$, respectively, and
applying Cauchy--Schwarz gives the two bounds. Full proofs are given in
\Cref{prop:value-error,prop:physics-error}.
\end{proof}
Both uncertainties depend on the same joint covariance $\widehat\Sig_{n,m}$, so
value and differential observations affect both. In particular, differential
observations can reduce value uncertainty even away from the observed value
locations. This effect is illustrated in \Cref{fig:piks-vs-krr}: at the same
value budget, additional derivative observations tighten the uncertainty band
and improve the reconstruction in regions poorly covered by value data alone.

\vspace{1em}
\begin{remark}[Computable form]
\label{rem:pw-gram}
As usual in kernel methods \citep{brogat2026fast}, the operator expressions above reduce to
finite-dimensional Gram computations. A push-through
identity gives
$\sigma_V^2(x)=k(x,x)-k_x^\top(K+\lambda I)^{-1}k_x$, where
$k_x=((k(x_i,x))_{i=1}^n,\,
(\sqrt{\omega}\,\cD_1k(z_j,x))_{j=1}^m)$ and $K$ is the augmented
Gram matrix. Likewise for $\sigma_{\cD}$.
\end{remark}

\subsection{Active PIKS (A-PIKS)}
\label{subsec:two-phase}

We introduce A-PIKS by equipping PIKS with greedy acquisition rules based on
the uncertainty certificates of \Cref{prop:pw-bounds}. Following
\Cref{sec:background-active-krr}, differential and value queries are
selected by maximizing their respective current uncertainties.
A-PIKS applies these rules in two phases, sampling differential observations
first and value observations second. Full pseudocode is given in
\Cref{alg:two-phase}.

\paragraph{Two-phase greedy sampling.}
Let $\eta_V,\eta_{\cD}>0$ be target uncertainty tolerances.

\emph{Phase I: Differential sampling.}
Starting from no observations, after $j$ differential queries, select
\[
  z_{j+1}\in\argmax_{z\in\Omega}\sigma_{\cD,j}(z),
\]
until
\(
  \sup_{z\in\Omega}\sigma_{\cD,j}(z)\leq\eta_{\cD}.
\)
Let $m$ be the resulting number of differential observations.

\emph{Phase II: Value sampling.}
Keeping the $m$ differential observations fixed, after $t$ value queries, select
\[
  x_{t+1}\in\argmax_{x\in\Omega}\sigma_{V,t}(x),
\]
until
\(
  \sup_{x\in\Omega}\sigma_{V,t}(x)\leq\eta_V.
\)
Let $n$ be the resulting number of value observations.

\paragraph{Thresholds and budgets.}
The greedy sequences do not depend on the tolerances, which only decide when each
phase stops, so the designs are nested. In practice one fixes the budgets $(m,n)$,
as in \Cref{sec:numerical}; since the maximal uncertainty is non-increasing, this
amounts to taking as tolerances the certificates reached,
$\eta_{\cD}=\sup_z\sigma_{\cD,m}(z)$ and $\eta_V=\sup_x\sigma_{V,n}(x)$. The bounds
of \Cref{sec:main-results} therefore also hold at fixed budgets.

\subsection{Efficient A-PIKS implementation}
\label{subsec:efficient-implementation}

A-PIKS repeatedly maximises the current uncertainty over $\Omega$. On a finite
candidate set $X\subseteq\Omega$, a direct implementation becomes costly as
the number of selected points grows, so we maintain the Gram inverse and
candidate uncertainties incrementally.

\paragraph{Incremental updates.}
At a given step, let $K_{t-1}$ be the current augmented Gram matrix, and
\(
  G_{t-1}:=(K_{t-1}+\lambda I)^{-1}.
\)
For a new query $x_t$, let $\kappa_t$
be its cross-Gram vector with previous observations, and define
$w_t:=G_{t-1}\kappa_t$ and $s_t:=\lambda+\sigma_{t-1}^2(x_t)$.
The first ingredient is a bordered inverse update:
\begin{equation}
\label{eq:bordered-update-main}
G_t=
\begin{pmatrix}
G_{t-1}+s_t^{-1}w_t w_t^\top & -s_t^{-1}w_t \\
-s_t^{-1}w_t^\top & s_t^{-1}
\end{pmatrix},
\end{equation}
which costs $\mathcal O(t^2)$ instead of recomputing the inverse from scratch.
The second ingredient is an incremental uncertainty update. For a candidate
$a$, let $\kappa_{a,t-1}$ be its cross-Gram vector with previous observations
and $k_t(a)$ its covariance with the new query. Defining
\(
  g_t(a):=k_t(a)-\kappa_{a,t-1}^\top w_t,
\)
the uncertainty updates as
\begin{equation}
\label{eq:variance-downdate-main}
  \sigma_t^2(a)
  =
  \sigma_{t-1}^2(a)
  -
  \frac{g_t(a)^2}{s_t}.
\end{equation}
The same updates are used in
both phases, with Phase~II initialised from Phase~I. Derivations and pseudocode
are given in \Cref{lem:bordered,lem:downdate,alg:efficient-piks}.

\paragraph{Complexity gains.}
For $|X|\gg T$, the cost over $T$ selected points is
$\mathcal O(|X|T^2)$ time and $\mathcal O(T^2+|X|)$ memory; see
\Cref{prop:complexity}. \Cref{tab:complexity-variants} compares this with a
hybrid implementation, which updates only the inverse incrementally, and a
naive implementation, which recomputes both quantities.  Since $w_t$ is shared across candidates, each uncertainty update costs
$\mathcal O(t)$ rather than $\mathcal O(t^2)$.  \Cref{fig:complexity_A_B_C} confirms the scaling empirically.
\begin{table}[h]
\centering
\renewcommand{\arraystretch}{1.2}
\setlength{\tabcolsep}{4pt}
\begin{tabular}{@{}lcc@{}}
\toprule
\textbf{Method} & \textbf{Per step} & \textbf{Cumulative} \\
\midrule
Efficient
& $\mathcal O(t^2+|X|t)$
& $\mathcal O(T^3+|X|T^2)$ \\
Hybrid
& $\mathcal O(t^2+|X|t^2)$
& $\mathcal O(T^3+|X|T^3)$ \\
Naive
& $\mathcal O(t^3+|X|t^2)$
& $\mathcal O(T^4+|X|T^3)$ \\
\bottomrule
\end{tabular}
\caption{Per-step and cumulative complexity of the three A-PIKS
implementations over candidate set $X$.}
\label{tab:complexity-variants}
\end{table}

%% file: sections/04_theory.tex
\section{Theoretical analysis}
\label{sec:main-results}

This section develops the convergence analysis of A-PIKS.
\Cref{subsec:assumptions} states the assumptions used throughout.
\Cref{subsec:rates} gives the main convergence theorem.
\Cref{subsec:torus-example} gives explicit rates in a periodic Sobolev setting.
Full proofs are given in \Cref{app:proofs}.
Throughout, $a\lesssim b$ means $a\leq Cb$ for a constant $C$ independent
of $m$ and $n$, and $a\asymp b$ means both $a\lesssim b$ and
$b\lesssim a$.

\subsection{Assumptions}
\label{subsec:assumptions}

We state the assumptions under which the convergence guarantees of A-PIKS are
derived. The first five are standard. The final assumption is the key
additional condition in our analysis. It plays a similar role to the
value-derivative capacity decomposition of~\citep{brogat2026fast}, but is
pointwise rather than distributional, as needed for our uniform uncertainty bounds.

\begin{assumption}[Noiseless observations]
\label{ass:noiseless}
The observations are generated by an unknown target function
$\ustar:\Omega\to\mathbb R$, with
$y_i=\ustar(x_i)$ and $d_j=\cD \ustar(z_j)$.
\end{assumption}
Value and differential observations are exact. Noisy or
misspecified observations are left for future work.

\begin{assumption}[Differential operator]
\label{ass:operator}
The operator $\cD$ is a linear differential operator of finite order.
\end{assumption}
Examples include directional derivatives, Laplacians, and general linear
partial differential operators.

\begin{assumption}[Kernel regularity]
\label{ass:kernel}
The kernel $k$ is sufficiently regular that, for every $z\in\Omega$,
$\phD(z):=\cD_1k(z,\cdot)\in\cH$ and
\[
  \cD u(z)=\ipH{u}{\phD(z)} .
\]
\end{assumption}
For sufficiently smooth kernels, this is the standard derivative reproducing
property; see, e.g.,~\citep[Corollary 4.36]{steinwart2008kernels}.

\begin{assumption}[Bounded features]
\label{ass:bounded}
There exist finite constants
\[
  \kappa_{\cV}^2
  :=\sup_{x\in\Omega}\normH{\phi(x)}^2,
  \qquad
  \kappa_{\cD}^2
  :=\sup_{z\in\Omega}\normH{\phD(z)}^2,
\]
and we write
$\kappa^2:=\max(\kappa_{\cV}^2,\kappa_{\cD}^2)$.
\end{assumption}
On compact domains, this condition follows when the value and differential
feature maps are continuous.

\begin{assumption}[Attainability]
\label{ass:attainability}
The target function satisfies $\ustar\in\cH$.
\end{assumption}
This is the well-specified setting in kernel regression.

\begin{assumption}[Bounded synthesis]
\label{ass:coercivity}
Define
\[
  \Ker\cD
  :=\{u\in\cH:\cD u(z)=0\ \text{for all }z\in\Omega\},
\]
let $P_\perp$ denote the orthogonal projection onto $(\Ker\cD)^\perp$, and
write $\phi_\perp(x):=P_\perp\phi(x)$. There exists $W<\infty$ such that, for
every $x\in\Omega$, there is a finite signed measure $\nu_x$ satisfying
$\|\nu_x\|_{TV}\le W$ and
\begin{equation}
\label{eq:coercivity}
  \phi_\perp(x)
  =
  \int_\Omega \phD(z)\,d\nu_x(z).
\end{equation}
\end{assumption}
The space $\Ker\cD$ is invisible to differential observations, while
$\phi_\perp(x)$ is the component they can inform. The assumption provides a
uniform representation of this component in terms of differential
representers, allowing the Phase~I uncertainty bound to be transferred to the
value phase. The geometric range theorem gives
$\overline{\operatorname{span}}\{\phD(z):z\in\Omega\}=(\Ker\cD)^\perp$
(\Cref{prop:geom-range}), but this density is only qualitative;
\Cref{ass:coercivity} makes it quantitative. It plays a role similar to the
capacity decomposition of \citet{brogat2026fast}, adapted to uniform uncertainty
bounds, and depends on $\cD$, the kernel and the domain. Equivalent formulations are given in \Cref{app:proofs}. An explicit setting satisfying this assumption is given in \Cref{subsec:torus-example}.

\subsection{A-PIKS convergence rates}
\label{subsec:rates}

We establish the convergence guarantees of A-PIKS in three steps. We first
bound the differential phase in \Cref{lem:phase-D}, then the value phase in
\Cref{lem:phase-V}, and finally combine the two in \Cref{thm:phase-V}.
The results are stated for the threshold protocol of \Cref{subsec:two-phase};
as explained there, they equally bound the certificates
$\sup_z\sigma_{\cD}(z)$ and $\sup_x\sigma_V(x)$ reached after fixed budgets
$(m,n)$.

\begin{lemma}
\label{lem:phase-D}
The physics phase satisfies
\begin{equation}
\label{eq:phase-D}
  m\,\eta_{\cD}^2
  \leq
  \frac{\kappa_{\cD}^2}
       {\log(1+\omega\kappa_{\cD}^2/\lambda)}
  \gamma\bigl(\SigD,\lambda/\omega\bigr).
\end{equation}
\end{lemma}
\begin{proof}[Proof sketch]
By the stopping rule, every selected physics point has uncertainty above
$\eta_{\cD}$, giving a lower bound proportional to $m\eta_{\cD}^2$.
The concavity bound of \Cref{lem:convex} and the determinant identity of
\Cref{lem:det} upper bound the same accumulated uncertainty by
$\gamma(\SigD,\lambda/\omega)$. Combining the two gives
\eqref{eq:phase-D}. The full proof is given in \Cref{lem:phaseI-gain}.
\end{proof}

\cref{lem:phase-D} reduces the Phase~I analysis to controlling the information gain of
the differential kernel.

\begin{lemma}
\label{lem:phase-V}
The value phase satisfies
\begin{equation}
\label{eq:chain-V}
  \eta_V^2
  \leq
  \frac{\kappa_{\cV}^2}
       {n\log(1+\kappa_{\cV}^2/\lambda)}
  \left[
    \gamma_{\Ker}(\lambda)
    +
    n\log\!\left(
      1+\frac{W^2\eta_{\cD}^2}
               {\lambda}
    \right)
  \right],
\end{equation}
where \(\widehat\Sig_{\Ker}\) denotes the value covariance restricted to \(\Ker\cD\), and \(\gamma_{\Ker}(\lambda):=\gamma(\widehat\Sig_{\Ker},\lambda)\).
\end{lemma}
\begin{proof}[Proof sketch]
The stopping rule lower bounds the accumulated value uncertainty, while
\Cref{lem:convex,lem:det} upper bound it by the Phase~II information gain.
Fischer's inequality splits this gain along
$\cH=\Ker\cD\oplus(\Ker\cD)^\perp$. The contribution on $\Ker\cD$ gives
$\gamma_{\Ker}(\lambda)$. On $(\Ker\cD)^\perp$, the Phase~I stopping rule
controls the physics uncertainty, and \Cref{ass:coercivity} transfers this
control to the value representers. This gives \eqref{eq:chain-V}.
The full proof is given in \Cref{thm:phaseII-final}.
\end{proof}

\Cref{lem:phase-V} separates the value uncertainty into a component on
$\Ker\cD$ and one controlled by Phase~I.

\begin{theorem}[A-PIKS convergence rate]
\label{thm:phase-V}
Suppose
\[
  \gamma_{\Ker}(\lambda)
  =\mathcal O(n^{\alpha_{\Ker}}\log n),\,
  \gamma\bigl(\SigD,\lambda/\omega\bigr)
  =\mathcal O(m^{\alpha_{\cD}}\log m),
\]
with $\alpha_{\Ker},\alpha_{\cD} \in [0, 1)$. For
$\lambda\asymp\kappa^2$ and $\omega\asymp1$,
\begin{align}
  \eta_{\cD}^2
  &\lesssim
  m^{\alpha_{\cD}-1}\log m,
  \label{eq:eta-D}\\
  \eta_V^2
  &\lesssim
  \left(
    n^{\alpha_{\Ker}-1}\log n
    +
    m^{\alpha_{\cD}-1}\log m
  \right).
  \label{eq:eta-V}
\end{align}
Moreover, both phases terminate after finitely many queries for any
$\eta_{\cD},\eta_V>0$.
\end{theorem}
\begin{proof}[Proof sketch]
The physics rate follows from \Cref{lem:phase-D} and sublinear physics
information gain. For the value rate, substitute the bound of
\Cref{lem:phase-D} into \Cref{lem:phase-V} and use $\log(1+x)\leq x$.
Finite termination of Phase~I follows from \Cref{lem:phase-D}. For Phase~II,
the information gain is bounded by the maximum information gain of standard
value-only KRR, whose sublinear growth yields finite termination by the same
stopping-rule argument. The full proof is given in \Cref{thm:unified-rate}.
\end{proof}
The value-phase rate in \eqref{eq:eta-V} separates into a value term
$n^{\alpha_{\Ker}-1}\log n$, corresponding to the component in $\Ker\cD$
that is invisible to differential observations and learned during Phase~II,
and a differential term $m^{\alpha_{\cD}-1}\log m$, corresponding to the
physics-visible component controlled during Phase~I. For fixed $n$, increasing $m$ improves the
bound until
\(
  m^{\alpha_{\cD}-1}\log m
  \lesssim
  n^{\alpha_{\Ker}-1}\log n.
\)
Beyond this regime, the value term dominates and additional physics
observations no longer improve the leading-order rate. Thus saturation is
caused by the physics-invisible component in $\Ker\cD$.

\begin{figure*}[t]
\centering
\begin{tikzpicture}
\node[anchor=south west,inner sep=0] (img) at (0,0)
  {\includegraphics[width=0.8\textwidth]
  {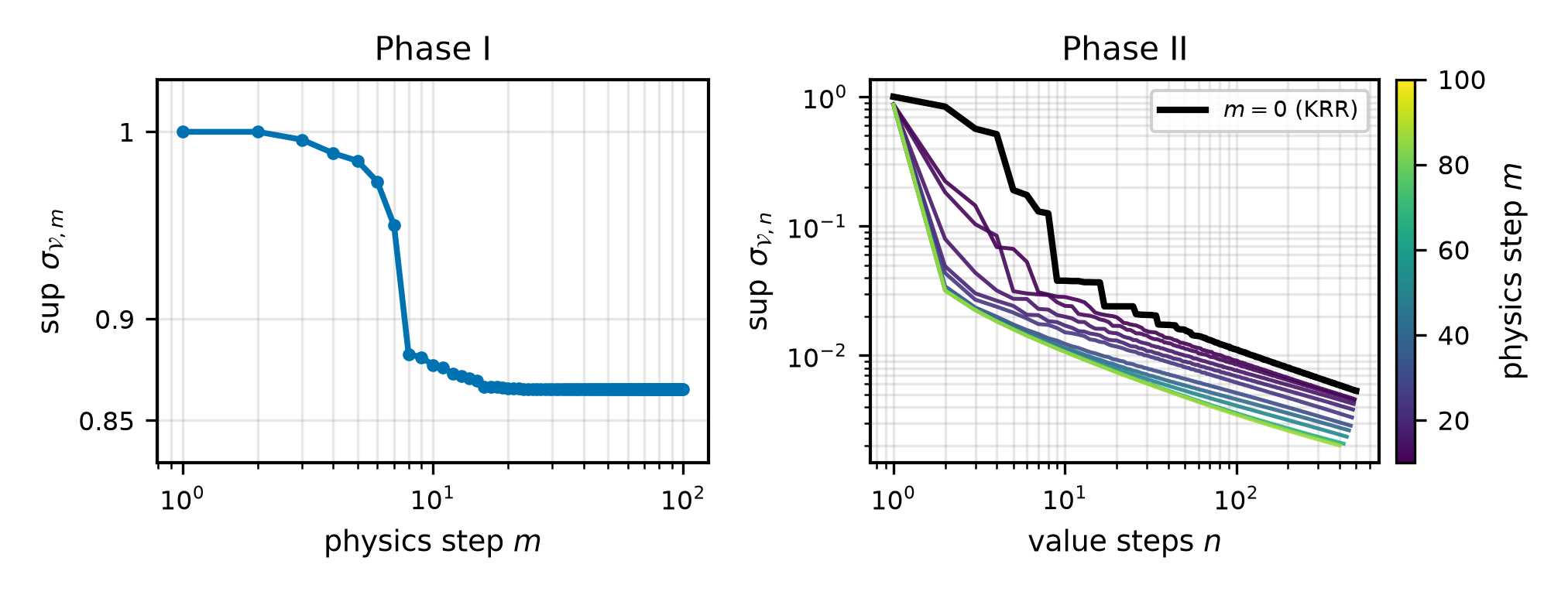}};
\begin{scope}[x={(img.south east)},y={(img.north west)},
    every node/.style={circle,draw=black,fill=white,
    inner sep=1pt,font=\footnotesize\bfseries}]
  \node at (0.157,0.76) {a};
  \node at (0.276,0.607) {b};
  \node at (0.390,0.365) {c};
  \node at (0.616,0.776) {d};
  \node at (0.779,0.367) {e};
  \node at (0.852,0.477) {f};
\end{scope}
\end{tikzpicture}
\caption{
Effect of the physics budget on value learning, in the 1D torus setting of \Cref{subsec:num-1d}.
Left: maximum value uncertainty after Phase~I, before any value query: (a) no
coverage yet, (b) drop once physics covers the domain, (c) floor $1/\norm{1}_{\cH}$ left by the constant mode.
Right: Phase~II value uncertainty against the number of value queries, for
different physics budgets $m$; $m=0$ is classical KRR: (d) KRR before its value
queries cover the domain, (e) the curves merge for large $m$ (saturation), (f) KRR
stays above every physics-assisted curve.
}
\label{fig:saturation-decay}
\end{figure*}

\subsection{Explicit rates for a partial Laplacian on the torus}
\label{subsec:torus-example}

The rates of \Cref{thm:phase-V} depend on the problem-specific exponents
$\alpha_{\Ker}$ and $\alpha_{\cD}$. To illustrate these rates, we compute
the exponents explicitly for a partial Laplacian on the torus, using the information-gain bound of \citet{vakili2021information}, which applies exactly on the torus since the Mercer eigenfunctions are Fourier modes.

\paragraph{Periodic Sobolev setting.} Let $\Omega=\mathbb T^d$ with a periodic Mat\'ern kernel of order
$s>d/2+2$, so that $\cH\cong H^s(\mathbb T^d)$, and let
\[
  \cD
  =
  \sum_{i\in S}\partial_{z_i}^2,
  \qquad
  |S|=p,
  \qquad
  d_0:=d-p.
\]

\begin{corollary}[Explicit torus rate,
  {\normalfont\Cref{thm:torus-rate}}]
\label{cor:torus}
Under the setting above,
\begin{align}
  \eta_{\cD}^2
  &\lesssim
  m^{\alpha_{\cD}-1}\log m,
  \\
  \eta_V^2
  &\lesssim
  \left(
    n^{\alpha_{\Ker}-1}\log n
    +
    m^{\alpha_{\cD}-1}\log m
  \right),
\end{align}
with
\[
  \alpha_{\Ker}
  =
  \frac{d_0}{2s},
  \qquad
  \alpha_{\cD}
  =
  \frac{d}{2(s-2)}.
\]
\end{corollary}

\begin{proof}[Proof sketch]
For a Fourier index $k\in\mathbb Z^d$, write
$k_S=(k_i)_{i\in S}$. Fourier diagonalisation shows that $\Ker\cD$
consists of the modes with $k_S=0$, hence is identified with
$H^s(\mathbb T^{d_0})$. On $(\Ker\cD)^\perp$, one has $k_S\neq0$, so the symbol of $\cD$ is
bounded away from zero, verifying \Cref{ass:coercivity}; see
\Cref{subsec:verification}. Fourier modes are bounded eigenfunctions of both the
kernel restricted to $\Ker\cD$ (eigendecay $\beta=2s/d_0$) and the differential kernel
$\cD_1\cD_2k$ (eigenvalues $\lesssim(1+|k|^2)^{-(s-2)}$, eigendecay $\beta=2(s-2)/d$, and
$\beta>1$ exactly when $s>d/2+2$). The bound of \citet[Thm.~3]{vakili2021information}
(\Cref{lem:vakili}) then gives $\alpha=1/\beta$. Substitution into
\Cref{thm:phase-V} gives the stated rates. The full proof is given in
\Cref{thm:torus-rate}.
\end{proof}
The corollary makes the role of differential observations explicit. For a
partial Laplacian, $\cD$ is insensitive to Fourier modes depending only on the
$d_0$ untouched coordinates, which must therefore be learned from value
observations. As $\cD$ acts on more coordinates, $d_0$ decreases and less
remains for the value phase. For the full Laplacian, only the constant mode
remains invisible, and the value contribution reduces to $\log n/n$. Both exponents decrease with the smoothness $s$.
The sample sizes $m$ and $n$ therefore play distinct roles. Increasing $m$
reduces the differential contribution until it falls below the residual value
term, after which further improvement requires additional value observations.
This is the saturation behaviour of \Cref{thm:phase-V}.

\begin{remark}[What the bound says about budgets]
\label{rem:budget}
Ignoring logarithms, write \eqref{eq:eta-V} as
$a\,n^{\alpha_{\Ker}-1}+b\,m^{\alpha_{\cD}-1}$ and impose a cost
$c_Vn+c_{\cD}m\le B$. The minimiser of this bound satisfies
$m\propto n^{(2-\alpha_{\Ker})/(2-\alpha_{\cD})}$. On the torus,
$\alpha_{\Ker}<\alpha_{\cD}$, so the physics budget grows faster than the value
budget.
\end{remark}

%% file: sections/05_numerical.tex
\section{Numerical experiments}
\label{sec:numerical}

This section presents numerical experiments for A-PIKS. The goal is to
illustrate the behaviour predicted by the analysis of
\Cref{sec:main-results}, first in one dimension, and then on the
two-dimensional torus setting of \Cref{cor:torus}. All experiments use the
efficient implementation of \Cref{subsec:efficient-implementation}. 

\begin{figure*}[t]
\centering
\includegraphics[width=0.8\textwidth]
  {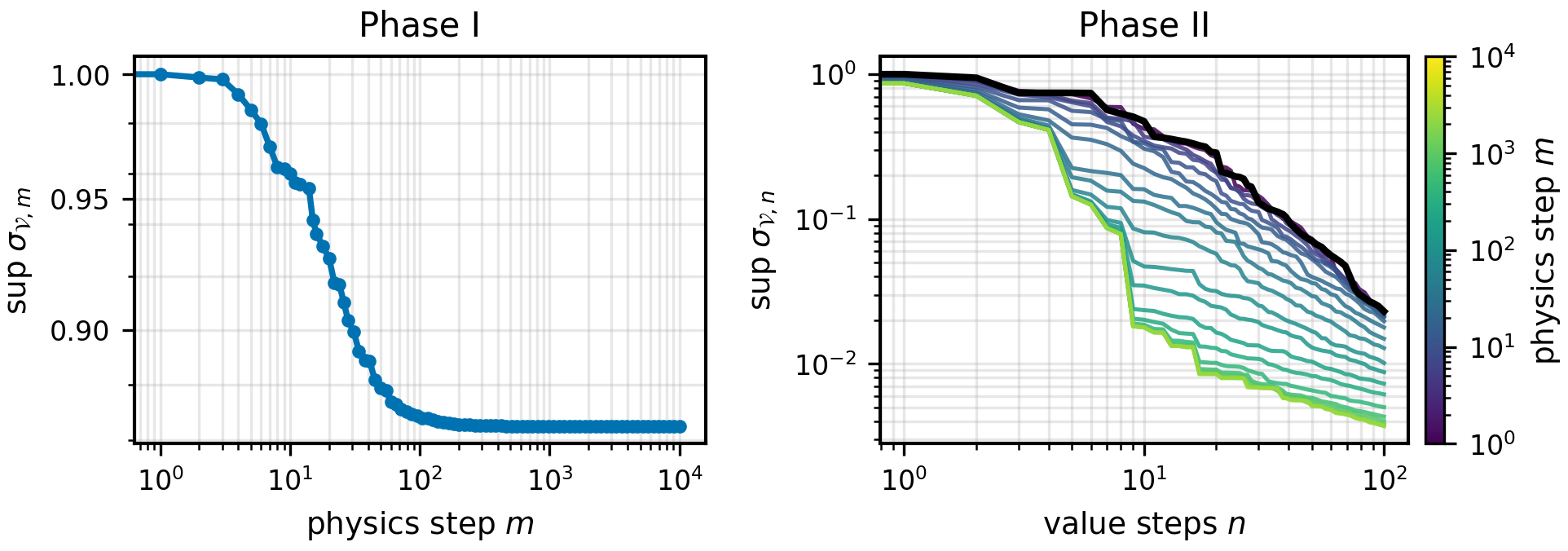}
\caption{
Two-phase A-PIKS on $\mathbb T^2$ with
$\cD=\partial_x^2$.
Left: maximum value uncertainty after physics observations only, against $m$.
Right: Phase~II value uncertainty against the number of value queries, for
different physics budgets; the black curve corresponds to $m=0$.
}
\label{fig:torus-2d-decay}
\end{figure*}

\subsection{One-dimensional experiment}
\label{subsec:num-1d}

\paragraph{Problem setup.} We take the one-dimensional torus
$\Omega=\mathbb T^1=\mathbb R/2\mathbb Z$, identified with $[-1,1)$, a periodic
Mat\'ern kernel of smoothness $\nu=3.5$ and lengthscale $\ell=2$, so that
$\cH\cong H^4(\mathbb T^1)$, and the operator $\cD=d^2/dx^2$. In this case,
$\Ker\cD$ is the one-dimensional space of constants, which belong to $\cH$, so
physics observations determine the function up to an additive constant.
\Cref{ass:coercivity} holds with the explicit constant
$W=1/8$ (\Cref{subsec:verification}), and the setting is an
instance of \Cref{cor:torus} with $d=1$ and $d_0=0$. We use
$\omega=16/\cD_1\cD_2k(0,0)$, $\lambda=10^{-3}$, the target
$\ustar(x)=\sin(2\pi x)$, and regular candidate grids with
$|X|=|Z|=2000$ points.
For the plots below, we denote by
\[
  \bar\sigma_{\cD}(j)
  :=
  \max_{z\in Z}\sigma_{\cD,j-1}(z),
  \qquad
  \bar\sigma_V(t)
  :=
  \max_{x\in X}\sigma_{V,t-1}(x)
\]
the maximum physics and value uncertainties immediately before the
corresponding greedy query.

\begin{figure}[h]
\centering
\begin{tikzpicture}
\node[anchor=south west,inner sep=0] (img) at (0,0)
  {\includegraphics[width=0.78\linewidth]
  {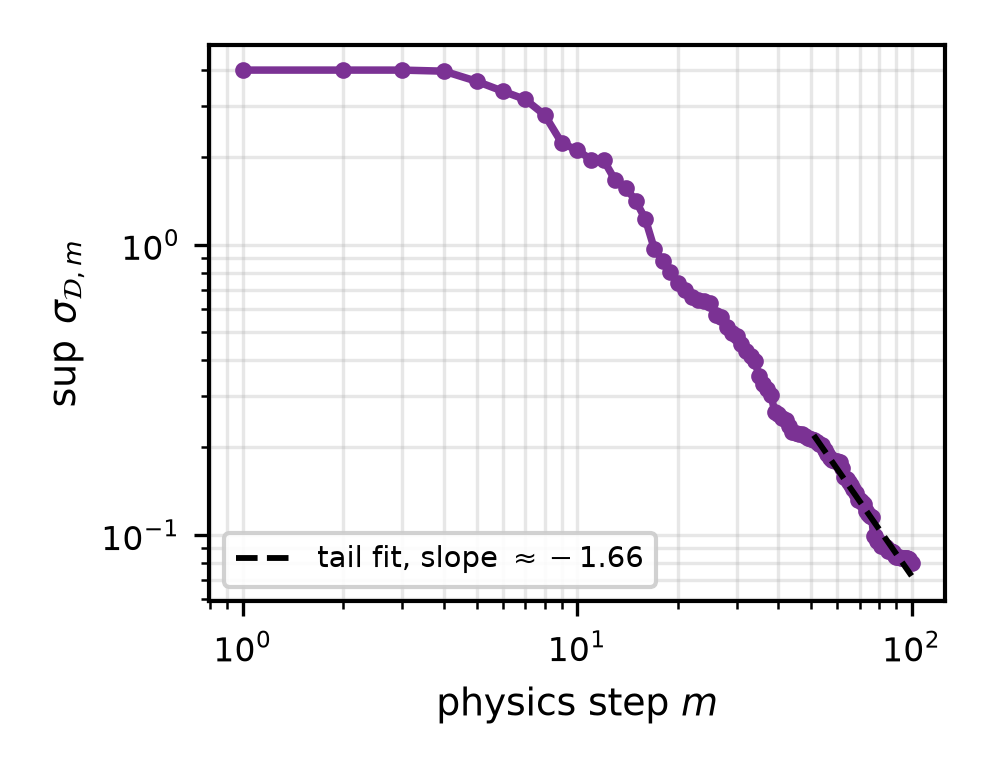}};
\begin{scope}[x={(img.south east)},y={(img.north west)},
    every node/.style={circle,draw=black,fill=white,
    inner sep=1pt,font=\footnotesize\bfseries}]
  \node at (0.323,0.85) {a};
  \node at (0.6,0.60) {b};
  \node at (0.813,0.38) {c};
\end{scope}
\end{tikzpicture}
\caption{
Phase~I physics uncertainty $\bar\sigma_{\cD}$ against the physics budget.
(a) Initial coverage regime. (b) Rapid decrease once the domain is coarsely
covered. (c) Tail regime, with dashed log--log fit.
}
\label{fig:phase1-decay}
\end{figure}

\paragraph{Physics improves subsequent value learning.}
\Cref{fig:phase1-decay} shows the decay of the physics uncertainty during
Phase~I. After an initial coverage regime, $\bar\sigma_{\cD}$ decreases with
the physics budget $m$, as predicted by \Cref{lem:phase-D}. \Cref{fig:saturation-decay} shows how these physics observations affect the
value phase. The left panel records the value uncertainty after Phase~I alone, while the right panel starts Phase~II from different physics budgets $m$. Physics alone cannot resolve the
constant mode: after Phase~I, $\sup_x\sigma_V(x)$ settles at
$1/\norm{1}_{\cH}\approx0.865$, whatever the value of $\lambda$, and only value
observations can go below this level.
Larger budgets improve the initial decrease of value uncertainty, but the
curves become increasingly close for large $m$, suggesting the saturation
predicted by \Cref{thm:phase-V}. We isolate this effect next.

\begin{figure}[ht]
\centering
\includegraphics[width=0.78\linewidth]
  {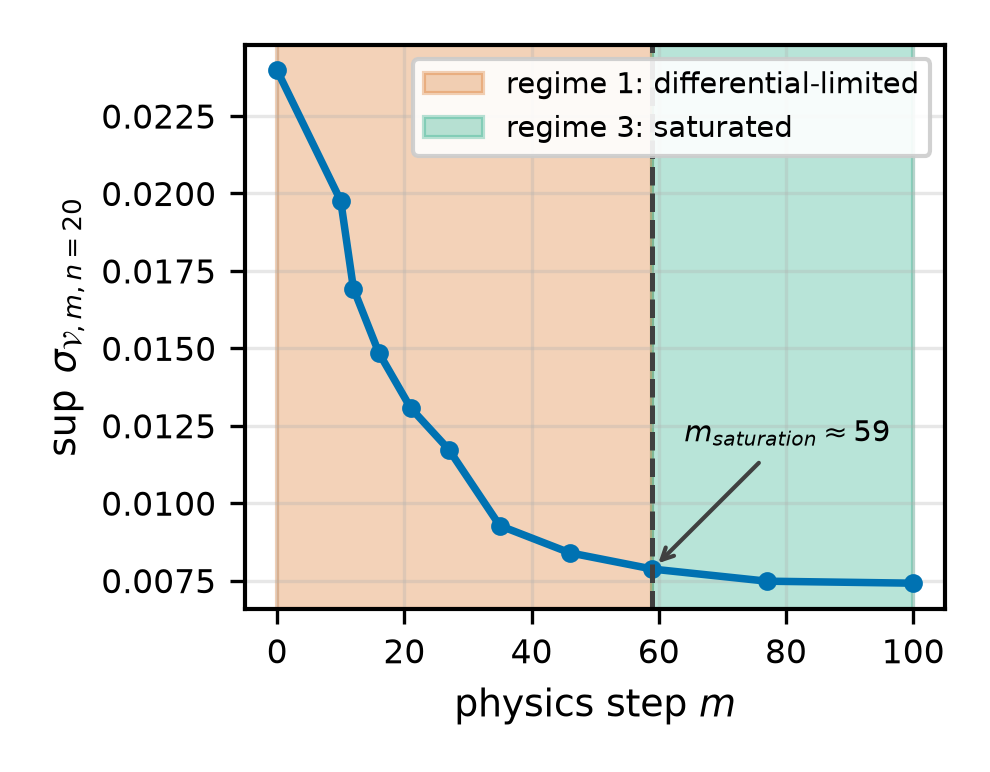}
\caption{
Value uncertainty after $n=20$ value queries as a function of the physics
budget $m$. The dashed line marks the observed crossover
$m_\star\approx59$ between the physics-limited and saturated regimes.
}
\label{fig:saturation-regimes}
\end{figure}

\paragraph{Physics eventually saturates.}
\label{subsec:num-regimes}
To test saturation directly, we fix the value budget at $n=20$ and vary $m$.
\Cref{fig:saturation-regimes} shows substantial gains for small $m$, followed
by a flattening beyond $m_\star\approx59$.
This matches
\Cref{thm:phase-V}: once the physics-dependent term falls below the remaining
value term, additional physics observations have little effect.

\begin{remark}
\label{rem:num-realised-error}
The experiments report the uncertainty certificates. By \Cref{prop:pw-bounds}, multiplying them by
$\normH{\ustar}$ gives pointwise error bounds uniform over the RKHS ball of
that radius. For a fixed target, these bounds can be conservative because the
realised error depends on its distribution across kernel modes.
For completeness, \Cref{fig:fork-error} in the appendix reports the realised
error and shows the same qualitative behaviour. Our rates describe how both
budgets improve the certified accuracy; actual errors may decay faster, and we do
not establish matching reconstruction rates. \Cref{app:baselines} compares A-PIKS
with non-adaptive designs at equal budgets.
\end{remark}

\begin{remark}[Kernels outside \Cref{ass:coercivity}]
\label{rem:num-gaussian}
For the Gaussian kernel on $[-1,1]$ with $\cD=d/dx$, the RKHS contains no nonzero
constant function~\citep[Cor.~4.44]{steinwart2008kernels}, so $\Ker\cD=\{0\}$,
\Cref{ass:coercivity} fails and \Cref{thm:phase-V} does not apply. A similar
plateau of the value uncertainty is nevertheless observed numerically. We
attribute it to almost-constant functions, whose RKHS norm is moderate and whose
derivatives are almost zero, so that they are barely seen by derivative
observations. Its analysis is left for future work.
\end{remark}

\subsection{Two-dimensional torus experiment}
\label{subsec:num-2d}

\paragraph{Problem setup.} We finally consider the setting of \Cref{cor:torus}. We take
\(
  \Omega=\mathbb T^2=(\mathbb R/2\mathbb Z)^2
\)
with a periodic Mat\'ern kernel of lengthscale $\ell=2$ and smoothness $\nu=3.5$ (so $s=\nu+d/2=4.5$), ridge
$\lambda=10^{-4}$, and the partial Laplacian
\(
  \cD=\partial_x^2.
\)
Here $d_0=1$ and $\Ker\cD$ contains all functions depending only on the coordinate $y$, so the physics-invisible component is now
infinite-dimensional.

\paragraph{Physics improves value learning.}
\Cref{fig:torus-2d-decay} shows the value uncertainty. Physics alone leaves
substantial residual uncertainty because it cannot resolve the nontrivial
space $\Ker\cD$ (left). In Phase~II, larger physics budgets reduce the
initial uncertainty, with diminishing gains as $m$ increases (right).

\paragraph{Qualitative comparison with the theoretical rate.}
For this problem, \Cref{cor:torus} gives an explicit dependence of the value
uncertainty on both $n$ and $m$. The empirical curves reproduce its two main
features: increasing $m$ improves the physics-dependent part of the rate,
while the remaining dependence on $n$ is governed by the component in
$\Ker\cD$. For illustration, we instantiate the dependence predicted by
\Cref{cor:torus} using the corresponding exponents
$\alpha_{\Ker}$ and $\alpha_{\cD}$: for this setting ($d=2$, $d_0=1$, $s=4.5$),
\Cref{cor:torus} gives $\eta_V^2\lesssim n^{-8/9}\log n+m^{-3/5}\log m$. The resulting curves are shown in
\Cref{fig:torus-2d-bound} and exhibit the same qualitative behaviour.

%% file: sections/conclusion.tex
\section{Conclusion}
We introduced A-PIKS, a two-phase active learning method for physics-informed
kernel regression based on computable value and differential uncertainty
certificates, with an efficient incremental implementation. In the noiseless
setting, we proved finite termination and convergence rates separating the
contributions of value and physics observations, revealing saturation once
uncertainty is dominated by the component invisible to $\cD$. The experiments
illustrate this transition.
Several questions remain open. Can a joint greedy rule choose adaptively
between value and differential queries while balancing the two uncertainty
scales and retaining comparable guarantees?  How can the analysis be extended to noisy or misspecified physics observations? Exact observations give deterministic certificates, and exact differential
labels also arise from a known PDE right-hand side. With noisy observations,
kernel confidence bounds~\citep{srinivas2010gaussian} provide a starting point,
at the price of additional noise control and probabilistic guarantees; with
inexact physics or $\ustar\notin\cH$, bias and approximation errors must also be
controlled~\citep{doumeche2025physics}.

%% file: appendix/A_proofs.tex
\section{Proofs of the two-phase convergence bounds}
\label{app:proofs}

We keep the notation of \Cref{sec:background}. The value and physics
representers are $\phi(x)=k(x,\cdot)$ and $\phD(z)=\cD k(z,\cdot)$, with
empirical covariance operators
\[
  \begin{aligned}
    \SigV&=\sum_{i=1}^n\phi(x_i)\otimes\phi(x_i),\\
    \SigDt&=\omega\,\SigD
    =\omega\sum_{j=1}^m\phD(z_j)\otimes\phD(z_j).
  \end{aligned}
\]
We write $\widehat\Sig_{n,m}=\SigV+\SigDt$ for the joint
covariance and $\gamma(G,\lambda)=\log\det(I+G/\lambda)$ for the information
gain of a positive Gram operator $G$.

The analysis of Phase~II is conducted relative to the frozen Phase~I
preconditioner $M=(\SigDt+\lambda I)^{-1/2}$. 

\subsection{Pointwise uncertainty measures}
\label{subsec:uncertainty}

\begin{proposition}[Value error]
\label{prop:value-error}
Let $\hat u$ be the noiseless PIKS estimator of
\cite{brogat2026fast}. Then, for every $x\in\Omega$,
\[
  \begin{aligned}
    \lvert\hat u(x)-\ustar(x)\rvert
    &\le \normH{\ustar}\,\sigma_V(x),\\
    \sigma_V^2(x)&:=\lambda\,
    \normH{(\widehat\Sig_{n,m}+\lambda I)^{-1/2}\phi(x)}^2.
  \end{aligned}
\]
\end{proposition}

\begin{proof}
\emph{Step 1 (estimator identity).}
In the noiseless regime the estimator is
$\hat u=(\widehat\Sig_{n,m}+\lambda I)^{-1}\widehat\Sig_{n,m}\ustar$. Writing
$\widehat\Sig_{n,m}=(\widehat\Sig_{n,m}+\lambda I)-\lambda I$,
\[
  \hat u-\ustar=-\lambda\,(\widehat\Sig_{n,m}+\lambda I)^{-1}\ustar .
\]

\emph{Step 2 (reproducing property).}
By the reproducing identity $g(x)=\ipH{g}{\phi(x)}$,
\[
  \hat u(x)-\ustar(x)
  =-\lambda\,\ipH{(\widehat\Sig_{n,m}+\lambda I)^{-1}\ustar}{\phi(x)} .
\]

\emph{Step 3 (Cauchy--Schwarz).}
Splitting the resolvent into two half-powers and applying Cauchy--Schwarz,
\[
  \begin{aligned}
    \lvert\hat u(x)-\ustar(x)\rvert
    &\le\lambda\,
    \bigl\|(\widehat\Sig_{n,m}+\lambda I)^{-1/2}\ustar\bigr\|\\
    &\quad{}\times
    \bigl\|(\widehat\Sig_{n,m}+\lambda I)^{-1/2}\phi(x)\bigr\| .
  \end{aligned}
\]
Since $\widehat\Sig_{n,m}+\lambda I\succeq\lambda I$, the first factor is at most
$\normH{\ustar}/\sqrt{\lambda}$; absorbing the remaining $\sqrt\lambda$ into
$\sigma_V(x)=\sqrt{\lambda\,\ipH{\phi(x)}{(\widehat\Sig_{n,m}+\lambda I)^{-1}\phi(x)}}$
yields the claim.
\end{proof}

\begin{proposition}[Physics error]
\label{prop:physics-error}
With the same estimator, for every $z\in\Omega$,
\[
    \lvert\cD \hat u(z)-\cD \ustar(z)\rvert
    \le \normH{\ustar}\,\sigma_{\cD}(z),
\]
\[
    \sigma_{\cD}^2(z):=\lambda\,
    \bigl\|(\widehat\Sig_{n,m}+\lambda I)^{-1/2}\phD(z)\bigr\|_{\cH}^2.
\]
\end{proposition}

\begin{proof}
The only new ingredient is the differentiation identity
\[
  \begin{aligned}
    \cD \hat u(z)&=\ipH{\hat u}{\phD(z)},\\
    \ipH{g}{\phD(z)}&=\cD g(z)\qquad \forall g\in\cH,
  \end{aligned}
\]
i.e.\ $\phD(z)=\cD^*\phi(z)$ is the Riesz representer of the functional
$g\mapsto\cD g(z)$. Replacing $\phi(x)$ by $\phD(z)$ in Steps~2--3 of the
proof of \Cref{prop:value-error} yields the claim verbatim.
\end{proof}

\begin{remark}[From covariance operator to Gram matrix; GP variance; independence of $y$]
\label{rem:gram-gp}
\emph{(i)~Computability.}
The uncertainty measure $\sigma_V^2(x)=\lambda\,\ipH{\phi(x)}{(\widehat\Sig_{n,m}+\lambda I)^{-1}\phi(x)}$
involves the inverse of an operator on the (possibly infinite-dimensional) RKHS.
To evaluate it in practice we pass to the finite augmented Gram matrix.

Let $\widehat\Sig_{n,m}=\SigV+\SigDt=\hat S^*\hat S$ with the
sampling operator
$\hat S:\cH\to\R^{n+m}$,
\[
  \hat Su=\bigl(\ipH{\phi(x_i)}{u},\,\sqrt{\omega}\,\ipH{\phD(z_j)}{u}\bigr),
\]
and write $L_\lambda:=\hat S\hat S^*+\lambda I\in\R^{(n+m)\times(n+m)}$ for the
augmented Gram matrix (block form $K+\lambda I$).
Set $T_\lambda:=\widehat\Sig_{n,m}+\lambda I=\hat S^*\hat S+\lambda I$.

\smallskip\noindent\emph{Push-through.}
Multiplying $\hat S T_\lambda=\hat S(\hat S^*\hat S+\lambda I)=(\hat S\hat S^*+\lambda I)\hat S
=L_\lambda\hat S$ on the right by $T_\lambda^{-1}$ gives
$\hat S T_\lambda^{-1}=L_\lambda^{-1}\hat S$, hence
$\hat S^*L_\lambda^{-1}=T_\lambda^{-1}\hat S^*$.

\smallskip\noindent\emph{Resolvent identity.}
From $I=T_\lambda^{-1}T_\lambda=T_\lambda^{-1}(\widehat\Sig_{n,m}+\lambda I)$ we get
$\lambda T_\lambda^{-1}=I-T_\lambda^{-1}\widehat\Sig_{n,m}=I-\hat S^*L_\lambda^{-1}\hat S$.
Applied to $\phi(x)$ and using $\ipH{\phi(x)}{\phi(x)}=k(x,x)$,
\[
  \begin{aligned}
    \sigma_V^2(x)
    &=\lambda\,\ipH{\phi(x)}{T_\lambda^{-1}\phi(x)}\\
    &=k(x,x)-(\hat S\phi(x))^\top L_\lambda^{-1}(\hat S\phi(x)).
  \end{aligned}
\]
The cross-kernel vector is
$\hat S\phi(x)=\mathbf{k}_x=\bigl(k(x,x_i),\,\sqrt{\omega}\,\cD k(x,z_j)\bigr)$,
so
\[
  \;
  \sigma_V^2(x)
  =k(x,x)-\mathbf{k}_x^\top(K+\lambda I)^{-1}\mathbf{k}_x,
  \;
\]
with $K$ the unregularised augmented Gram matrix.
The matrix $L_\lambda^{-1}=(K+\lambda I)^{-1}$ is already available from the PIKS
solve; evaluating $\sigma_V(x)$ at a test point therefore costs one matrix--vector
product and a quadratic form.
The same resolvent argument with $\phD(z)$ in place of $\phi(x)$ yields the
finite-dimensional formula for $\sigma_{\cD}(z)$.

\smallskip
\emph{(ii)~GP variance.} This is exactly the predictive posterior variance of
the augmented Gaussian process~\cite{rasmussen2006gaussian}; greedy PIKS is therefore
uncertainty sampling on a derivative-augmented GP.

\emph{(iii)~No dependence on $y$.} The bound $\sigma_V(x)$ depends only on the
\emph{locations} $\{x_i,z_j\}$, never on the observed values $\{y_i,d_j\}$: the
greedy criterion is purely geometric.
\end{remark}

\subsection{Proof strategy for convergence of greedy sampling}
\label{subsec:philosophy}

The proofs of both phases share a single template, which we record once.
\begin{enumerate}[label=\arabic*.,leftmargin=2em]
  \item \textbf{Fundamental inequality (from the stopping rule).} Every accepted
        query $\psi_t$ has posterior variance above the threshold,
        $\sigma_{t-1}^2(\psi_t)\ge(\text{threshold})^2$; summing over the $T$
        accepted steps gives a lower bound
        \[
          \sum_{t=1}^T\sigma_{t-1}^2(\psi_t)\;\ge\;(\text{threshold})^2\cdot T .
        \]
  \item \textbf{Upper bound by the information gain.} The concavity bridge
        (Lemma~\ref{lem:convex}) and the determinant telescoping
        (Lemma~\ref{lem:det}) turn the same sum into $\gamma_T=\gamma(\widehat\Sig_T,\lambda)$:
        \[
          \sum_{t=1}^T\sigma_{t-1}^2(\psi_t)\;\le\; \frac{\kappa^2}{\log(1+\kappa^2/\lambda)} \,\gamma_T .
        \]
  \item \textbf{Sublinearity $\Rightarrow$ termination + rate.} If
        $\gamma_T=o(T)$ (\Cref{lem:vakili}), combining the two
        inequalities forces $(\text{threshold})^2=o(1)$: only finitely many steps
        can exceed a fixed threshold (\emph{termination}), and the explicit
        sublinear exponent gives the \emph{rate}.
\end{enumerate}

\subsection{Technical lemmas}
\label{subsec:tech-lemmas}

Each lemma is stated and then proved.

\begin{lemma}[Concavity bridge]
\label{lem:convex}
If $0\le\sigma_{t-1}^2(\psi_t)\le\kappa^2$ for all $t$, then
\[
  \sum_{t=1}^T \sigma_{t-1}^2(\psi_t)
  \;\le\;
  \frac{\kappa^2}{\log(1+\kappa^2/\lambda)}\,
  \sum_{t=1}^T\log\!\Bigl(1+\tfrac{\sigma_{t-1}^2(\psi_t)}{\lambda}\Bigr).
\]
\end{lemma}
\begin{proof}
The map $g(x)=\log(1+x/\lambda)$ is concave with $g(0)=0$, so on
$[0,\kappa^2]$ it lies above its chord:
$g(x)\ge(x/\kappa^2)\,g(\kappa^2)$. Rearranging,
$x\le(\kappa^2/\log(1+\kappa^2/\lambda))\,g(x)$; summing over $t$ with
$x=\sigma_{t-1}^2(\psi_t)$ gives the claim.
\end{proof}

\begin{lemma}[Loewner monotonicity]
\label{lem:loewner}
If $0\preceq A\preceq B$ then $\log\det(I+A/\lambda)\le\log\det(I+B/\lambda)$.
\end{lemma}
\begin{proof}
By the min-max principle $\lambda_i(I+A/\lambda)\le\lambda_i(I+B/\lambda)$ for
all $i$, hence the product of eigenvalues, i.e.\ the determinant, increases.
\end{proof}

\begin{lemma}[Sylvester identity; Fredholm determinant]
\label{lem:sylvester}
Let $\Phi=[\psi_1,\dots,\psi_T]:\R^T\to\cH$, $K_T=\Phi^*\Phi\in\R^{T\times T}$
the Gram matrix, and $\hat C_T=\Phi\Phi^*=\sum_t\psi_t\otimes\psi_t$ the
covariance operator on $\cH$. Then
\[
  \log\det\!\Bigl(I+\tfrac1\lambda\hat C_T\Bigr)
  =\log\det\!\Bigl(I+\tfrac1\lambda K_T\Bigr).
\]
\end{lemma}
\begin{proof}
The Weinstein--Aronszajn identity $\det(I+AB)=\det(I+BA)$ with
$A=\Phi/\lambda$, $B=\Phi^*$ shows $\hat C_T/\lambda$ and $K_T/\lambda$ share
the same nonzero spectrum; eigenvalues equal to $0$ contribute a factor $1$.
\end{proof}
\begin{remark}
In infinite dimension $\det(I+\hat C_T/\lambda)$ is a \emph{Fredholm}
determinant. It is well defined because $\hat C_T$ has finite rank $\le T$, so
the product $\prod_i(1+\mu_i/\lambda)$ is finite. This justifies all
operator-side log-determinants used below.
\end{remark}

\begin{lemma}[Determinant identity and telescoping]
\label{lem:det}
Let $\psi_1,\dots,\psi_T$ be the accepted queries and $K_t\in\R^{t\times t}$ the
Gram matrix of $\{\psi_1,\dots,\psi_t\}$. Denote by
\[
  \begin{aligned}
    \sigma_{t-1}^2(\psi_t)
    &:=\normH{\psi_t}^2
      -\mathbf{k}_t^\top(K_{t-1}+\lambda I)^{-1}\mathbf{k}_t,\\
    \mathbf{k}_t&:=\bigl(\ipH{\psi_s}{\psi_t}\bigr)_{s<t},
  \end{aligned}
\]
the predictive variance of the new query against the regularised Gram block.
Then
\[
  \sum_{t=1}^T\log\!\Bigl(1+\tfrac{\sigma_{t-1}^2(\psi_t)}{\lambda}\Bigr)
  =\log\det\!\Bigl(I+\tfrac1\lambda K_T\Bigr)
  =\gamma_T .
\]
\end{lemma}
\begin{proof}
We argue on the finite-dimensional Gram matrix and transfer to the covariance
operator only at the last step, via Lemma~\ref{lem:sylvester}.

\emph{Step 1 (bordered Gram matrix).}
Write $K_t^{(\lambda)}:=K_t+\lambda I_t$. Appending the query $\psi_t$ borders
$K_{t-1}^{(\lambda)}$ with the cross-column $\mathbf{k}_t$ and the diagonal entry
$\lambda+\normH{\psi_t}^2$:
\[
  K_t^{(\lambda)}
  =\begin{pmatrix}
     K_{t-1}^{(\lambda)} & \mathbf{k}_t \\[2pt]
     \mathbf{k}_t^\top & \lambda+\normH{\psi_t}^2
   \end{pmatrix}.
\]

\emph{Step 2 (Schur factorisation).}
Block Gaussian elimination gives the unit lower-triangular factorisation
\[
  K_t^{(\lambda)}
  =\begin{pmatrix} I & 0 \\[2pt] \mathbf{k}_t^\top (K_{t-1}^{(\lambda)})^{-1} & 1 \end{pmatrix}
   \begin{pmatrix} K_{t-1}^{(\lambda)} & \mathbf{k}_t \\[2pt] 0 & s_t \end{pmatrix},
\]
where
\[
  s_t=\lambda+\normH{\psi_t}^2
  -\mathbf{k}_t^\top(K_{t-1}^{(\lambda)})^{-1}\mathbf{k}_t .
\]
The first factor has determinant $1$, and the Schur complement is exactly
$s_t=\lambda+\sigma_{t-1}^2(\psi_t)$. Hence
\[
  \det K_t^{(\lambda)}=\bigl(\lambda+\sigma_{t-1}^2(\psi_t)\bigr)\,\det K_{t-1}^{(\lambda)} .
\]

\emph{Step 3 (telescoping).}
Iterating from the empty matrix ($\det K_0^{(\lambda)}=1$),
$\det(K_T+\lambda I)=\prod_{t=1}^T\bigl(\lambda+\sigma_{t-1}^2(\psi_t)\bigr)$.
Taking logarithms and factoring $\lambda$ out of each term cancels the
$T\log\lambda$ coming from $\det(K_T+\lambda I)=\lambda^T\det(I+K_T/\lambda)$:
\[
  \sum_{t=1}^T\log\!\Bigl(1+\tfrac{\sigma_{t-1}^2(\psi_t)}{\lambda}\Bigr)
  =\log\det\!\Bigl(I+\tfrac1\lambda K_T\Bigr).
\]

\emph{Step 4 (back to the covariance).}
By the Sylvester identity (Lemma~\ref{lem:sylvester}),
$\log\det(I+K_T/\lambda)=\log\det(I+\hat C_T/\lambda)$ with
$\hat C_T=\sum_{t=1}^T\psi_t\otimes\psi_t$, which is $\gamma_T$ by definition.
\end{proof}
\begin{remark}
One could equivalently apply the matrix determinant lemma directly on the
covariance side, to the \emph{Fredholm} determinant $\det(I+\hat C_t/\lambda)$:
the rank-one update $\hat C_t=\hat C_{t-1}+\psi_t\otimes\psi_t$ gives
$\det(I+\hat C_t/\lambda)=\det(I+\hat C_{t-1}/\lambda)\,(1+\sigma_{t-1}^2(\psi_t)/\lambda)$,
and the same telescoping follows. We preferred the finite-dimensional Gram
route because the Schur complement makes the predictive variance
$\sigma_{t-1}^2(\psi_t)$ explicit and keeps all determinants finite.
\end{remark}

\begin{lemma}[Log-determinant triangle inequality]
\label{lem:logdet-tri}
For $A,B\succeq0$,
\[
  \log\det\!\bigl(I+A+B\bigr)\;\le\;\log\det\!\bigl(I+A\bigr)+\log\det\!\bigl(I+B\bigr).
\]
\end{lemma}
\begin{proof}
Write $\log\det(I+A+B)-\log\det(I+A)=\log\det\bigl(I+(I+A)^{-1/2}B(I+A)^{-1/2}\bigr)$
by factoring out $I+A$. Since $(I+A)^{-1}\preceq I$, congruence gives
$(I+A)^{-1/2}B(I+A)^{-1/2}\preceq B$, and Lemma~\ref{lem:loewner} (with
$\lambda=1$) yields
$\log\det(I+(I+A)^{-1/2}B(I+A)^{-1/2})\le\log\det(I+B)$.
\end{proof}

\begin{lemma}[Bad-student inequality for covariances]
\label{lem:badstudent}
For $\phi=\phi_1+\phi_2$,
$\phi\otimes\phi\preceq2\,\phi_1\otimes\phi_1+2\,\phi_2\otimes\phi_2$.
Consequently, writing $\SigV[]=\sum_t\phi(x_t)\otimes\phi(x_t)$ with the
orthogonal split $\phi=\phi_{\parallel}+\phi_{\perp}$,
$\SigV[]\preceq2(\widehat\Sig_{\parallel}+\widehat\Sig_{\perp})$.
\end{lemma}
\begin{proof}
For any $h$, $\ipH{h}{\phi}^2=(\ipH{h}{\phi_1}+\ipH{h}{\phi_2})^2
\le2\ipH{h}{\phi_1}^2+2\ipH{h}{\phi_2}^2$ by $2ab\le a^2+b^2$. This is the
quadratic-form statement of the operator inequality; summing over $t$ gives the
covariance version.
\end{proof}

\begin{lemma}[Fischer inequality]
\label{lem:fischer}
For $M=\begin{pmatrix}A&B\\B^*&C\end{pmatrix}\succeq0$ in block form,
$\det M\le\det A\,\det C$, hence $\log\det M\le\log\det A+\log\det C$, with
equality iff $B=0$.
\end{lemma}
\begin{proof}
For $C\succ0$ (else perturb by $\varepsilon I$ and let $\varepsilon\to0$), the
Schur factorisation gives $\det M=\det(A-BC^{-1}B^*)\det C$. Since $M\succeq0$,
$BC^{-1}B^*\succeq0$, so $A-BC^{-1}B^*\preceq A$ and the determinant decreases
on the PSD cone.
\end{proof}

\begin{lemma}[From information gain to effective dimension]
\label{lem:calandriello}
With $\theta_i$ the eigenvalues of $K_T$ and
$d_{\mathrm{eff}}(\lambda):=\operatorname{Tr}\!\bigl(K_T(K_T+\lambda I)^{-1}\bigr)
=\sum_i\theta_i/(\theta_i+\lambda)$,
\[
  \gamma(K_T,\lambda) \;\le\; \bigl(1+\log(1+\|K_T\|/\lambda)\bigr)\,d_{\mathrm{eff}}(\lambda).
\]
\end{lemma}
\begin{proof}[Proof~\cite{calandriello2017second}]
Multiply each term of $\gamma(K_T,\lambda)=\sum_i\log(1+\theta_i/\lambda)$ by
$\tfrac{\theta_i/\lambda+1}{\theta_i/\lambda+1}$ and split:
\[
  \gamma(K_T,\lambda)
  =\sum_i\log\!\bigl(1+\tfrac{\theta_i}{\lambda}\bigr)\tfrac{\theta_i/\lambda}{\theta_i/\lambda+1}
  +\sum_i\frac{\log(1+\theta_i/\lambda)}{\theta_i/\lambda+1}.
\]
In the first sum bound $\log(1+\theta_i/\lambda)\le\log(1+\|K_T\|/\lambda)$ and
recognise $\sum_i\tfrac{\theta_i}{\theta_i+\lambda}=d_{\mathrm{eff}}$; in the
second use $\log(1+u)\le u$ to get $\sum_i\tfrac{\theta_i/\lambda}{\theta_i/\lambda+1}=d_{\mathrm{eff}}$.
Adding the two bounds gives the claim.
\end{proof}

This lemma allows to link the information gain to the effective dimension, which is a useful quantity used by \citet{brogat2026fast}.

\subsection{Bound in terms of information gain}
\label{subsec:info-gain}

\paragraph{Conventions.}
We adopt two simplifications throughout this subsection.

\smallskip
\noindent\emph{(1) Unnormalised PIKS.} We work with the unnormalised objective;
the normalised estimator is recovered at the end via
Lemma~\ref{lem:norm-equiv} (Appendix~\ref{app:impl}).

\smallskip
\noindent\emph{(2) Physics weight in the feature map.} We absorb $\omega$ into
the physics representer, $\psi(z):=\sqrt{\omega}\,\phD(z)$, so that
\[
  \begin{aligned}
    \SigDt&=\sum_{j=1}^m\psi(z_j)\otimes\psi(z_j)
    =\omega\,\SigD,\\
    \gamma(\SigD,\lambda/\omega)
    &=\log\det\bigl(I+\SigDt/\lambda\bigr).
  \end{aligned}
\]

\begin{definition}[Information gain and its maximum]
\label{def:info-gain}
For a Gram matrix $G$ of size $T$ built from a kernel $k$ and noise level
$\lambda>0$, $\gamma(G,\lambda):=\log\det(I+G/\lambda)$. The
\emph{maximum information gain} after $T$ rounds is
$\gamma_T^{\max}(\lambda):=\max_{|A|=T}\gamma(K_A,\lambda)$. \citet{vakili2021information}
bound $\gamma(K_A,\lambda)$ for \emph{any} set $A$ of $T$ points via the Mercer spectrum of $k$
(\Cref{lem:vakili}); in particular, the bound applies directly to the points selected by the
greedy rule.
\end{definition}

\begin{lemma}[Phase~I]
\label{lem:phaseI-gain}
With $\kappa_{\cD}^2=\sup_z\normH{\phD(z)}^2$, the physics phase satisfies
\[
  m\,\eta_{\cD}^2 \;\le\;
  \frac{\kappa_{\cD}^2}{\log(1+\omega\kappa_{\cD}^2/\lambda)}\;
  \gamma(\SigD,\lambda/\omega).
\]
\end{lemma}
\begin{proof}
\emph{Step 1 (fundamental inequality).}
Each accepted physics query satisfies, by the stopping rule,
$\sigma_{\cD,j-1}^2(\psi_j)\ge\omega\,\eta_{\cD}^2$, whence
$\sum_{j=1}^m\sigma_{\cD,j-1}^2(\psi_j)\ge\omega\,m\,\eta_{\cD}^2$.

\emph{Step 2 (concavity bridge).}
With $\psi_j=\sqrt\omega\,\phD(z_j)$ we have
$\sigma_{\cD,j-1}^2(\psi_j)\le\sup_z\normH{\psi(z)}^2=\omega\kappa_{\cD}^2$, so
Lemma~\ref{lem:convex} with $\kappa^2=\omega\kappa_{\cD}^2$ gives
\[
  \begin{aligned}
    \sum_{j=1}^m\sigma_{\cD,j-1}^2(\psi_j)
    &\le\frac{\omega\kappa_{\cD}^2}
      {\log(1+\omega\kappa_{\cD}^2/\lambda)}\\
    &\quad{}\times
      \sum_{j=1}^m\log\!\Bigl(1+\tfrac{\sigma_{\cD,j-1}^2(\psi_j)}{\lambda}\Bigr).
  \end{aligned}
\]

\emph{Step 3 (telescoping).}
By Lemma~\ref{lem:det},
$\sum_j\log(1+\sigma_{\cD,j-1}^2(\psi_j)/\lambda)
=\log\det(I+\SigDt/\lambda)=\gamma(\SigD,\lambda/\omega)$.
Combining Steps~1--3 and dividing by $\omega$,
\[
  m\,\eta_{\cD}^2
  \le\frac{\kappa_{\cD}^2}{\log(1+\omega\kappa_{\cD}^2/\lambda)}\,
  \gamma(\SigD,\lambda/\omega).
\]

\end{proof}

\begin{lemma}[Phase~II: log-determinant decomposition]
\label{lem:phaseII-decomp}
With $\widehat\Sig_{\ker}$ the value covariance restricted to $\ker\cD$ and
$\kappa_{\cV}^2=\sup_x\normH{\phi(x)}^2$,
\[
  n\,\eta_V^2 \;\le\;
  \frac{\kappa_{\cV}^2}{\log(1+\kappa_{\cV}^2/\lambda)}
  \bigl[\gamma(\widehat\Sig_{\ker},\lambda)+\gamma_{\perp}(\lambda)\bigr],
\]
where
$\gamma_{\perp}(\lambda):=\gamma\bigl(\SigV[\perp]+\SigDt,\lambda\bigr)
-\gamma(\SigD,\lambda/\omega)$.
\end{lemma}
\begin{proof}
\emph{Step 1 (fundamental inequality + concavity bridge).}
By the stopping rule, and Lemma~\ref{lem:convex},
\[
  \begin{aligned}
    n\,\eta_V^2
    &\le\sum_{t=1}^n\sigma_{\cV,t-1}^2(\phi_t)\\
    &\le\frac{\kappa_{\cV}^2}{\log(1+\kappa_{\cV}^2/\lambda)}
      \sum_{t=1}^n\log\!\Bigl(1+\tfrac{\sigma_{\cV,t-1}^2(\phi_t)}{\lambda}\Bigr).
  \end{aligned}
\]
\emph{Step 2 (telescoping with frozen Phase~I).}
The Phase~II updates start from $\SigDt+\lambda I$, so by
Lemma~\ref{lem:det},
\[
  \begin{aligned}
    \sum_{t=1}^n\log\!\Bigl(1+\tfrac{\sigma_{\cV,t-1}^2(\phi_t)}{\lambda}\Bigr)
    &=\log\det\!\Bigl(I+\tfrac{\SigDt+\SigV}{\lambda}\Bigr)\\
    &\quad{}-\log\det\!\Bigl(I+\tfrac{\SigDt}{\lambda}\Bigr).
  \end{aligned}
\]
\emph{Step 3 (Fischer split on $\ker\cD\oplus(\ker\cD)^\perp$).}
Since $\phD(z)\in(\ker\cD)^\perp$ for all $z$ (Proposition~\ref{prop:geom-range}),
$\SigDt$ is supported on $(\ker\cD)^\perp$, and in a basis adapted to
the split,
\[
  I+\tfrac{\SigDt+\SigV}{\lambda}
  =\begin{pmatrix} I+\SigV[\ker]/\lambda & * \\ * &
  I+(\SigV[\perp]+\SigDt)/\lambda\end{pmatrix}.
\]
Lemma~\ref{lem:fischer} gives
$\log\det(I+(\SigDt+\SigV)/\lambda)
\le\gamma(\widehat\Sig_{\ker},\lambda)
+\gamma(\SigV[\perp]+\SigDt,\lambda)$. Subtracting
$\gamma(\SigD,\lambda/\omega)=\log\det(I+\SigDt/\lambda)$
and recognising $\gamma_{\perp}$ proves the claim.
\end{proof}

\begin{remark}
An alternative proof for the step 3 can be obtained by using lemma \ref{lem:badstudent} and the log determinant triangle inequality \ref{lem:logdet-tri}, loosing a constant factor 2 in the bound.
\end{remark}

\begin{lemma}[Telescoping form of $\gamma_{\perp}$]
\label{lem:gammaperp-tel}
\[
    \gamma_{\perp}(\lambda)
    =\sum_{t=1}^n
      \log\!\Bigl(1+\tfrac{\sigma_{\perp,t-1}^2(\phi_{\perp}(x_t))}{\lambda}\Bigr),
\]
\[
    \sigma_{\perp,t-1}^2(\phi_{\perp}(x_t))
    =\lambda\,\bigl\|(\lambda I+\SigDt
      +\SigV[\perp,t-1])^{-1/2}\phi_{\perp}(x_t)\bigr\|^2,
\]
where $\phi_{\perp}(x_t)$ is the $(\ker\cD)^\perp$-component of $\phi(x_t)$ and
$\sigma_{\perp}^2$ is the (raw) predictive variance, consistent with
$\sigma_V^2,\sigma_{\cD}^2$.
\end{lemma}
\begin{proof}
The latter telescopes,
exactly as in Lemma~\ref{lem:det}, over the rank-one value updates
$\SigV[\perp,t]$, producing the stated residual variances against the
preconditioned operator.
\end{proof}

\begin{remark}
  By morphism of determinants and logarithms, we can observe that $\gamma_{\perp}(\lambda)=\log\det(I+(I+ \SigDt/\lambda)^{-1}\SigV[\perp,n]/\lambda)$ 
  And by using Calandriello lemma \ref{lem:calandriello}, we can bound $\gamma_{\perp}(\lambda)$ to the "cross effective dimension" $Tr((\SigDt+\lambda I)^{-1}\SigV[\perp,n])$, used in fast learning rates \cite{brogat2026fast}.
\end{remark}

\begin{lemma}[Reduction via Loewner and hypothesis (H)]
\label{lem:gammaperp-reduc}
Under Assumption~\ref{ass:coercivity} with constant $W$, for every $x$,
\[
  \begin{aligned}
    \sigma_{\perp}^2(\phi_{\perp}(x))
    &\le W^2\,\lambda\,
    \sup_{z}\bigl\|(\lambda I+\SigDt)^{-1/2}\phD(z)\bigr\|^2\\
    &=W^2\,\sup_z\sigma_{\cD}^2(z),
  \end{aligned}
\]
where $\sigma_{\cD}^2(z)=\lambda\|M\phD(z)\|^2$ is the physics uncertainty measure at the
end of Phase~I.
\end{lemma}
\begin{proof}
\emph{Step 1 (variance inflation).}
Let $A=\lambda I+\SigDt$ and $B=A+\SigV[\perp,t-1]$. Since $\SigV[\perp,t-1]\succeq0$,
$\lambda I\preceq A\preceq B$, and inversion reverses the Loewner order:
$B^{-1}\preceq A^{-1}$. No commutativity is needed: $B^{-1/2}AB^{-1/2}\preceq I$
gives $\|A^{1/2}B^{-1/2}\|\le1$, hence $\|B^{-1/2}A^{1/2}\|\le1$, i.e.\
$A^{1/2}B^{-1}A^{1/2}\preceq I$, which is $B^{-1}\preceq A^{-1}$ after congruence by
$A^{-1/2}$. Therefore, with $M=A^{-1/2}$,
$\sigma_{\perp}^2(\phi_{\perp}(x))=\lambda\langle\phi_\perp(x),B^{-1}\phi_\perp(x)\rangle
\le\lambda\langle\phi_\perp(x),A^{-1}\phi_\perp(x)\rangle=\lambda\|M\phi_{\perp}(x)\|^2$.

\emph{Step 2 (bounded synthesis).}
By Assumption~\ref{ass:coercivity} there is a signed measure $\nu_x$,
$\|\nu_x\|_{TV}\le W$, with $\phi_{\perp}(x)=\int\phD(z)\,d\nu_x(z)$. Since $M$
is bounded linear it passes under the (Pettis) integral, and the integral
Minkowski inequality gives
\[
  \begin{aligned}
    \|M\phi_{\perp}(x)\|
    &\le\int\|M\phD(z)\|\,d|\nu_x|(z)\\
    &\le\sup_z\|M\phD(z)\|\;\|\nu_x\|_{TV}\\
    &\le W\,\sup_z\|M\phD(z)\|.
  \end{aligned}
\]
Squaring and combining with Step~1 gives the claim.
\end{proof}

\begin{lemma}[Phase~I stopping rule $\Rightarrow$ uniform $\gamma_{\perp}$ bound]
\label{lem:gammaperp-final}
At the end of Phase~I the stopping rule gives
$\sup_z\sigma_{\cD}^2(z)=\lambda\sup_z\|M\phD(z)\|^2\le\eta_{\cD}^2$, hence
\[
  \gamma_{\perp}(\lambda)\;\le\;n\,\log\!\Bigl(1+\tfrac{W^2\,\eta_{\cD}^2}{\lambda}\Bigr).
\]
\end{lemma}
\begin{proof}
The Phase~I stopping rule guarantees, uniformly in $z$,
$\sigma_{\cD,m}^2(\phD(z))=\lambda\|M\phD(z)\|^2\le\eta_{\cD}^2$. Insert Lemma~\ref{lem:gammaperp-reduc} into
Lemma~\ref{lem:gammaperp-tel} and use monotonicity of $\log(1+\cdot)$:
\[
  \gamma_{\perp}(\lambda)
  \le\sum_{t=1}^n\log\!\Bigl(1+\tfrac{W^2\sup_z\sigma_{\cD}^2(z)}{\lambda}\Bigr)
  \le n\log\!\Bigl(1+\tfrac{W^2\eta_{\cD}^2}{\lambda}\Bigr).\qedhere
\]
\end{proof}

\begin{theorem}[Phase~II, assembled]
\label{thm:phaseII-final}
Combining Lemmas~\ref{lem:phaseII-decomp} and~\ref{lem:gammaperp-final} and
substituting the Phase~I bound
$\eta_{\cD}^2\le\frac{\kappa_{\cD}^2}{m\log(1+\omega\kappa_{\cD}^2/\lambda)}
\gamma(\SigD,\lambda/\omega)$ of Lemma~\ref{lem:phaseI-gain},
\[
  \begin{aligned}
    n\,\eta_V^2
    &\le\frac{\kappa_{\cV}^2}{\log(1+\kappa_{\cV}^2/\lambda)}
    \Biggl[\gamma(\widehat\Sig_{\ker},\lambda)\\
    &\quad{}+n\log\!\Biggl(1+\frac{W^2\kappa_{\cD}^2}{\lambda}\,
    \frac{\gamma(\SigD,\lambda/\omega)}
    {m\,\log(1+\omega\kappa_{\cD}^2/\lambda)}\Biggr)\Biggr].
  \end{aligned}
\]
This is the appendix form of \eqref{eq:chain-V}, and proves \Cref{thm:phase-V}
after dividing by $n$ and inserting the spectral bounds of
\Cref{subsec:bounding-gains}.
\end{theorem}
\begin{proof}
Immediate substitution.
\end{proof}

\subsection{From information gain to convergence rates}
\label{subsec:bounding-gains}

\paragraph{Information gain under eigendecay.}
We use the following bound of \citet{vakili2021information}, which holds for
\emph{any} set of points, in particular for the points selected by the greedy
rule.

\begin{lemma}[Information gain under eigendecay; {\citealp[Thm.~3 and Cor.~1]{vakili2021information}}]
\label{lem:vakili}
Let $\rho$ be a probability measure on $\Omega$ and
$k(x,x')=\sum_{j\ge1}\mu_j e_j(x)e_j(x')$ a Mercer decomposition, with $(e_j)$
orthonormal in $L^2(\rho)$, $\mu_1\ge\mu_2\ge\dots\ge0$,
$\sup_{j,x}|e_j(x)|\le B_e$ and $\sup_x k(x,x)\le\bar\kappa^2$. For any $T$ points
with Gram matrix $G$, any integer $J\ge1$ and any $\lambda>0$,
\[
  \gamma(G,\lambda)\le J\log\Bigl(1+\frac{\bar\kappa^2T}{\lambda J}\Bigr)
  +\frac{T}{\lambda}\,B_e^2\sum_{j>J}\mu_j .
\]
If moreover $\mu_j\le C_\mu j^{-\beta}$ with $\beta>1$, choosing
$J=\lceil (T/\lambda)^{1/\beta}\rceil$ gives
\[
  \gamma(G,\lambda)\le\Bigl(\frac{T}{\lambda}\Bigr)^{1/\beta}
  \Bigl[\log\Bigl(1+\frac{\bar\kappa^2T}{\lambda}\Bigr)+\frac{C_\mu B_e^2}{\beta-1}\Bigr]
  +\log\Bigl(1+\frac{\bar\kappa^2T}{\lambda}\Bigr).
\]
\end{lemma}
\begin{proof}
Write $k=k_P+k_O$, where $k_P$ keeps the first $J$ Mercer modes, so that
$G=G_P+G_O$ with $\operatorname{rank}G_P\le J$ and $(G_O)_{ii}\le B_e^2\sum_{j>J}\mu_j=:\delta_J$.
Then
\[
  \log\det(I+G/\lambda)=\log\det(I+G_P/\lambda)
  +\log\det\bigl(I+\lambda^{-1}(I+G_P/\lambda)^{-1/2}G_O(I+G_P/\lambda)^{-1/2}\bigr).
\]
Since $\log\det(I+A)\le\operatorname{tr}A$ and $\|(I+G_P/\lambda)^{-1}\|\le1$, the
second term is at most $\operatorname{tr}(G_O)/\lambda\le T\delta_J/\lambda$. The
matrix $G_P$ has at most $J$ nonzero eigenvalues, whose sum is at most
$\operatorname{tr}G\le\bar\kappa^2T$, so the AM--GM inequality gives
$\log\det(I+G_P/\lambda)\le J\log(1+\bar\kappa^2T/(\lambda J))$. For the second
claim, $\delta_J\le C_\mu B_e^2J^{1-\beta}/(\beta-1)$ by comparison with an integral, and the choice of $J$ gives
$T\delta_J/\lambda\le(T/\lambda)^{1/\beta}C_\mu B_e^2/(\beta-1)$. Choosing
$J\asymp(T/(\lambda\log T))^{1/\beta}$ instead gives the slightly sharper factor
$\log^{1-1/\beta}T$ of \citet{vakili2021information}.
\end{proof}

\paragraph{Termination.}
By \Cref{lem:vakili}, for any trace-class kernel with uniformly bounded
Mercer eigenfunctions and every~$J$,
\[
  \gamma_T/T\le J\log(1+\bar\kappa^2T/(\lambda J))/T+\delta_J/\lambda.
\]
Letting $T\to\infty$ and then $J\to\infty$ yields $\gamma_T=o(T)$, without any
eigendecay assumption. By the template of \Cref{subsec:philosophy}, Phase~I
therefore terminates in finitely many steps. The same argument, applied to the
value kernel, gives the termination of Phase~II.

\paragraph{Unified expression.}

\begin{theorem}[Optimised value rate]
\label{thm:unified-rate}
Assume that the kernel $k_0$ of $\Ker\cD$ and the differential kernel $\cD_1\cD_2k$ satisfy
\Cref{lem:vakili} with eigendecays $\beta_{\Ker},\beta_{\cD}>1$. For hyperparameters $\lambda \asymp \kappa^2$ and $\omega \asymp 1$, substituting the spectral bounds of
\Cref{lem:vakili} into \Cref{lem:phaseI-gain,thm:phaseII-final} yields
\[
  \eta_V^2 \lesssim
  \underbrace{n^{\alpha_{\Ker}-1}\log n}_{
    \substack{\text{value term}\\\text{invisible to physics}}
  }
  + \underbrace{m^{\alpha_{\cD}-1}\log m}_{\text{physics term}}
\]
with $\alpha_{\Ker}=1/\beta_{\Ker}$ and $\alpha_{\cD}=1/\beta_{\cD}$ in $[0,1)$.
\end{theorem}
\begin{proof}
Insert $\gamma(\widehat\Sig_{\ker},\lambda)=\mathcal O\bigl((n/\lambda)^{\alpha_{\Ker}}\log(1+\kappa_{\cV}^2n/\lambda)\bigr)$ and
$\gamma(\SigD,\lambda/\omega)=\mathcal O\bigl((\omega m/\lambda)^{\alpha_{\cD}}\log(1+\omega\kappa_{\cD}^2m/\lambda)\bigr)$,
given by \Cref{lem:vakili}, into \Cref{thm:phaseII-final}:
\begin{align}
  \eta_V^2 &\lesssim
    \frac{\kappa_{\cV}^2}{\lambda^{\alpha_{\Ker}}\log(1+\kappa_{\cV}^2/\lambda)}
    n^{\alpha_{\Ker}-1}\log\Bigl(1+\frac{\kappa_{\cV}^2n}{\lambda}\Bigr)   \notag\\
             &\quad{}+ \frac{\kappa_{\cV}^2}{\log(1+\kappa_{\cV}^2/\lambda)}
    \log\Bigl(1+\frac{\omega^{\alpha_{\cD}} W^2\kappa_{\cD}^2\, m^{\alpha_{\cD}-1}\log(1+\omega\kappa_{\cD}^2m/\lambda)}
    {\lambda^{1+\alpha_{\cD}}\log(1+\omega\kappa_{\cD}^2/\lambda)}\Bigr)
\end{align}

Taking $\lambda \asymp \kappa^2$ and $\omega \asymp 1$, and using $\log(1+x)\le x$ on the second term, we get the claim.
\end{proof}

\begin{remark}[Normalised hyperparameters]
\label{rem:norm-hyperparams}
By Lemma~\ref{lem:norm-equiv}, $\lambda\asymp\kappa^2$ and $\omega\asymp 1$ read
$\tilde\lambda\asymp\kappa^2/n$ and $\tilde\omega\asymp m/n$ in the normalised
objective.
\end{remark}

\paragraph{Torus example.}
On $\mathbb T^d$ with the partial Laplacian
$\cD=\sum_{i\in S}\partial_{x_i}^2$
($p=|S|$, $d_0=d-p$), the kernel of $\cD$ consists of functions depending only
on the $d_0$ untouched coordinates. Hence the kernel block has Sobolev
regularity $s$ in dimension $d_0$, while the orthogonal block has regularity
$s-2$ in dimension $d$. The exponents of
\Cref{thm:unified-rate} become explicit.

\begin{corollary}[Torus information gains]
\label{cor:vakili-torus}
In the setting of \Cref{subsec:torus-example}, with $s>d/2+2$,
\[
  \gamma_{\Ker}(\lambda)\lesssim\Bigl(\frac{n}{\lambda}\Bigr)^{\frac{d_0}{2s}}
  \log\Bigl(1+\frac{\kappa_{\cV}^2n}{\lambda}\Bigr),
  \qquad
  \gamma(\SigD,\lambda/\omega)\lesssim\Bigl(\frac{\omega m}{\lambda}\Bigr)^{\frac{d}{2(s-2)}}
  \log\Bigl(1+\frac{\omega\kappa_{\cD}^2m}{\lambda}\Bigr),
\]
and $\gamma_{\Ker}(\lambda)\le\log(1+\kappa_{\cV}^2n/\lambda)$ when $d_0=0$.
\end{corollary}
\begin{proof}
The real Fourier modes are orthonormal for the uniform measure on $\mathbb T^d$
and bounded by $B_e=\sqrt2$, and they diagonalise both kernels, so
\Cref{lem:vakili} applies exactly. The kernel $k_0$ of the value covariance
restricted to $\Ker\cD$ keeps the modes with $k_S=0$; its eigenvalues are the
Fourier coefficients $c_k\asymp(1+|k|^2)^{-s}$ indexed by $\mathbb Z^{d_0}$, so
$\mu_j\lesssim j^{-2s/d_0}$ and $\beta_{\Ker}=2s/d_0>1$ (for $d_0\ge1$). The differential kernel
$\cD_1\cD_2k$ has eigenvalues $(2\pi/L)^4|k_S|^4c_k\lesssim(1+|k|^2)^{-(s-2)}$
on $\mathbb Z^d$. Counting them,
$\#\{k:(1+|k|^2)^{-(s-2)}\ge t\}\asymp t^{-d/(2(s-2))}$, so
$\mu_j\lesssim j^{-2(s-2)/d}$, and $\beta_{\cD}=2(s-2)/d>1$ exactly when $s>d/2+2$.
For $d_0=0$, $\Ker\cD$ is spanned by the constants and the bound is the
rank-one case of \Cref{lem:vakili}.
\end{proof}

\begin{theorem}[Explicit torus rate]
\label{thm:torus-rate}
On $\mathbb T^d$ with $H^s$ kernel and partial Laplacian $\cD$, for all $s>d/2+2$, the optimised
value-phase bound is
\[
  \begin{aligned}
    \eta_V^2&\lesssim
    n^{\alpha_{\Ker}-1}\log n + m^{\alpha_{\cD}-1}\log m,\\
    \alpha_{\Ker}&=\frac{d_0}{2s},
    \qquad
    \alpha_{\cD}=\frac{d}{2(s-2)}.
  \end{aligned}
\]
When $d_0=0$ (full Laplacian) the kernel block is one-dimensional and the value
term reduces to $\frac{\log n}{n}$.
\end{theorem}
\begin{proof}
Apply \Cref{cor:vakili-torus} and substitute into \Cref{thm:unified-rate}.
For $\lambda\asymp\kappa^2$ and $\omega\asymp1$, the factors $\lambda^{-\alpha}$ are
constants and $\log(1+\kappa^2T/\lambda)\lesssim\log T$. For $d_0=0$ the kernel block is
spanned by the constant mode, so $\gamma_{\Ker}=\mathcal O(\log(1+n/\lambda))$.
\end{proof}

\subsection{Saturation in \texorpdfstring{$m$}{m}}
\label{subsec:saturation}

\begin{lemma}[Three regimes]
\label{lem:saturation}
Fix $n$. As a function of $m$, the upper bound
$\eta_V^2\lesssim n^{\alpha_{\Ker}-1}\log n+m^{\alpha_{\cD}-1}\log m$ of
\Cref{thm:unified-rate} exhibits:
\begin{enumerate}[label=\arabic*.,leftmargin=2em]
  \item \textbf{Differential-limited} ($m$ small): the term
        $m^{\alpha_{\cD}-1}\log m$ dominates; increasing $m$ improves
        $\eta_V$.
  \item \textbf{Saturation threshold} $m_\star$: the value of $m$ with
        $m_\star^{\alpha_{\cD}-1}\log m_\star\asymp n^{\alpha_{\Ker}-1}\log n$;
        beyond it the physics term is no longer the bottleneck of the bound.
  \item \textbf{Saturated} ($m\gg m_\star$): the bound is dominated by
        $\gamma(\widehat\Sig_{\ker},\lambda)$, independent of $m$.
\end{enumerate}
\end{lemma}
\begin{proof}
Both terms are positive; their sum is governed by the larger. Term~2 is the
crossover, obtained by equating the two summands. Since
$m\mapsto m^{\alpha_{\cD}-1}\log m\to0$ (as $\alpha_{\cD}<1$) while the value
term is constant in $m$, the maximum switches at $m_\star$.
\end{proof}
\begin{remark}[Saturation of the bound and a lower bound]
\label{rem:saturation-lower}
\Cref{lem:saturation} describes the upper bound: $m_\star$ is the crossover of its
two terms, not a threshold for the actual uncertainty or error. The floor itself
is nevertheless genuine. Restricting the variational form
$\sigma_V^2(x)=\sup_{u\neq0}u(x)^2/\bigl(\normH{u}^2+\lambda^{-1}(\sum_iu(x_i)^2+\omega\sum_j\cD u(z_j)^2)\bigr)$
(which follows from $\sigma_V^2(x)=\lambda\langle\phi(x),(\widehat\Sig_{n,m}+\lambda I)^{-1}\phi(x)\rangle$
by the Cauchy--Schwarz inequality for the inner product $\langle u,(\widehat\Sig_{n,m}+\lambda I)v\rangle$)
to $u\in\Ker\cD$, where the physics term vanishes, gives
\[
  \sigma_V^2(x)\;\ge\;\sigma_{0,n}^2(x),
\]
where $\sigma_{0,n}^2$ is the value-only KRR uncertainty for the kernel of $\Ker\cD$
(the reproducing kernel of $P_{\Ker}\cH$). This holds for any number and any
placement of the differential observations, so additional differential data
cannot push the value uncertainty below this $m$-independent level. We do not
claim a sharp characterisation of the saturation threshold.
\end{remark}
\begin{remark}
In the saturated regime $m/n\to\infty$ forces the normalised weight
$\tilde\omega=\omega m/n\to\infty$: the normalised hyperparameter diverges,
confirming that pushing $m$ beyond $m_\star$ without re-tuning $\omega$ is
counter-productive.
\end{remark}

\subsection{Equivalent formulations of
\texorpdfstring{\Cref{ass:coercivity}}{the bounded synthesis assumption}}\label{subsec:equivalence-hypotheses}

\begin{proposition}[Geometric range theorem]
\label{prop:geom-range}
$\overline{\mathrm{span}}\{\phD(z):z\in\Omega\}=(\ker\cD)^\perp$.
\end{proposition}
\begin{proof}
For $g\in\cH$, $g\perp\phD(z)\ \forall z\iff\cD g(z)=0\ \forall z\iff g\in\ker\cD$.
Hence $(\mathrm{span}\{\phD(z)\})^\perp=\ker\cD$; taking orthogonal complements
gives $\overline{\mathrm{span}}\{\phD(z)\}=(\ker\cD)^\perp$.
\end{proof}
\begin{remark}
Density is only \emph{qualitative}: it does not bound the number of terms, the
size of the coefficients, or their dependence on $x$. The greedy proof needs a
bound uniform in $x$ on $\|M\phi_{\perp}(x)\|$; this is exactly the
\emph{bounded-synthesis} strengthening encoded by (H)/(G)/(C$_\infty$).
\end{remark}

\begin{proposition}[Equivalence of the reconstruction hypotheses]
\label{prop:equivalence-hypotheses}
Fix $W\in(0,\infty)$. The following three statements are equivalent, and
their optimal constants coincide:
\[
  W=W_G=c_\infty=\|\mathcal G\|_{L^\infty\to L^\infty}.
\]

\medskip\noindent\textbf{(H) --- Bounded synthesis.}
For every $x\in\Omega$, there exists a finite signed measure $\nu_x$ on
$\Omega$ with $\|\nu_x\|_{TV}\le W$ such that
\[
  \phi_{\perp}(x)=\int_\Omega \phD(z)\,d\nu_x(z)
  \qquad\text{(Pettis integral in }\cH\text{).}
\]

\medskip\noindent\textbf{(G) --- Green kernel.}
The Green operator
$\mathcal G:=\cD^{-1}\!\!\restriction_{(\ker\cD)^\perp}$
(so $\mathcal G\cD=P_\perp$ on $\cH$) admits an integral kernel
$G(x,z)$ with
\[
  \begin{aligned}
    (\mathcal Gh)(x)&=G(x,\cdot) \ast h
    =\int_\Omega G(x,z)\,h(z)\,dz,\\
    W_G&:=\sup_x \|G(x,\cdot)\|_{\mathcal M(\Omega)}
    =\|\mathcal G\|_{L^\infty\to L^\infty}<\infty.
  \end{aligned}
\]

\medskip\noindent\textbf{(C$_\infty$) --- $L^\infty$ coercivity.}
There exists $c_\infty<\infty$ such that
\[
  \|v\|_\infty \le c_\infty\,\|\cD v\|_\infty
  \qquad \forall v\in(\ker\cD)^\perp.
\]
\end{proposition}
\begin{proof}
We prove the chain
$\text{(H)}\Rightarrow\text{(C}_\infty)\Rightarrow\text{(G)}\Rightarrow\text{(H)}$,
each arrow preserving the constant; the loop forces equality. Testing (H) against $g\in\cH$ and using the derivative reproducing identity gives
\[
  \begin{aligned}
    \ipH{g}{\phi_{\perp}(x)}&=\int\cD g(z)\,d\nu_x(z),\\
    \ipH{g}{\phi_{\perp}(x)}&=(P_\perp g)(x)=g_\perp(x).
  \end{aligned}
  \tag{H$'$}
\]
For $g\in(\ker\cD)^\perp$ one has $g_\perp=g$, so (H$'$) reads
$g(x)=\int\cD g(z)\,d\nu_x(z)$ directly.

\smallskip\noindent\emph{(H)$\Rightarrow$(C$_\infty$), $c_\infty\le W$.}
For $v\in(\ker\cD)^\perp$, $v_\perp=v$, so (H$'$) with $g=v$ gives
$v(x)=\int\cD v(z)\,d\nu_x(z)$, whence
$|v(x)|\le\|\cD v\|_\infty\|\nu_x\|_{TV}\le W\|\cD v\|_\infty$. Taking the
supremum over $x$, $\|v\|_\infty\le W\|\cD v\|_\infty$.

\smallskip\noindent\emph{(C$_\infty$)$\Rightarrow$(G), $W_G\le c_\infty$.}
For $h\in\mathrm{Im}\,\cD$ let $v=\mathcal Gh\in(\ker\cD)^\perp$ solve $\cD v=h$;
then $\|\mathcal Gh\|_\infty\le c_\infty\|h\|_\infty$, so $\mathcal G$ is a
bounded map into $L^\infty$ with norm $\le c_\infty$. For fixed $x$ the
functional $h\mapsto(\mathcal Gh)(x)$ is continuous on $\mathcal C(\Omega)$, so
Riesz representation yields a finite signed measure $G(x,\cdot)$ with
$(\mathcal Gh)(x)=\int G(x,z)h(z)\,dz$ and
$\|G(x,\cdot)\|_{\mathcal M}\le c_\infty$. Hence $W_G\le c_\infty$.

\smallskip\noindent\emph{(G)$\Rightarrow$(H), $W\le W_G$.}
Set $d\nu_x(z):=G(x,z)\,dz$. With $h=\cD g$ and $\mathcal G\cD=P_\perp$,
$\int\cD g(z)\,d\nu_x(z)=(\mathcal G\cD g)(x)=(P_\perp g)(x)=g_\perp(x)$, which
is (H$'$), hence (H), with $\|\nu_x\|_{TV}=\|G(x,\cdot)\|_{\mathcal M}\le W_G$.

\smallskip\noindent Chaining the three arrows gives
$c_\infty\le W\le W_G\le c_\infty$, hence equality throughout.
\end{proof}

\subsection{Examples satisfying
\texorpdfstring{\Cref{ass:coercivity}}{the bounded synthesis assumption}}
\label{subsec:verification}

\paragraph{1. Torus $\mathbb T^d$, partial Laplacian
$\cD=\sum_{i\in S}\partial_{x_i}^2$.}
Fourier diagonalisation gives the symbol $\delta_k=-\sum_{i\in S}k_i^2$ and the
Green kernel $G(s)=\sum_{k:\delta_k\neq0}\delta_k^{-1}e^{i\langle k,s\rangle}$.
By Parseval, $\|G\|_{L^2}^2=\sum_{k:\delta_k\neq0}|\delta_k|^{-2}<\infty$ when
the operator is elliptic of order $s$ with $s>d/2$, so $G\in L^2\subset L^1$ and
$W=\|G\|_{L^1(\mathbb T^d)}<\infty$. When $\cD$ is a \emph{partial} Laplacian
(non-elliptic), $G$ is a line measure: $W<\infty$ still holds (so (H) holds).
For instance, on $\mathbb T^1=\mathbb R/L\mathbb Z$ with $\cD=d^2/dx^2$ (the
setting of \Cref{subsec:num-1d}), the Green kernel on mean-zero functions is
$G(s)=-\frac{L^2}{2}B_2(s/L)$, where $B_2(t)=t^2-t+\frac16$ is the second Bernoulli
polynomial. With the normalised measure $ds/L$, this gives
$W\le\frac{L^2}{2}\int_0^1|B_2(t)|\,dt=\frac{L^2\sqrt3}{54}$. Since $\int\phD(z)\,dz=0$, the measure
$\nu_x+c\,dz/L$ also represents $\phi_\perp(x)$; optimising over $c$ (the median $c=-1/48$
of $B_2$) gives the sharp constant $W=\frac{L^2}{2}\int_0^1|B_2(t)+\tfrac1{48}|\,dt=\frac{L^2}{32}$,
i.e.\ $W=1/8$ for $L=2$.

\paragraph{2. Segment $[0,1]$, gradient $\cD=\partial_x$.}
$\ker\cD=\{\text{constants}\}$, the Green operator is
$\mathcal Gh(x)=\int_0^x h(t)\,dt$ (or its symmetrised version), and the Green
kernel is triangular, giving $W=1/2$. Explicitly on $\mathbb T^1$ the symbol is
$\delta_k=ik$, $G$ is the sawtooth $s\mapsto s-\pi$, and $W=\|G\|_{L^1}=\pi/2$.

\paragraph{3. Disk $\mathbb D^2$, Laplacian $\cD=\Delta$.}
$\ker\cD=$ harmonic functions on $\mathbb D^2$ (infinite-dimensional without
boundary conditions; reduce to the homogeneous Dirichlet case to make it
trivial). The Dirichlet Green function is explicit,
$G(x,z)=\tfrac{1}{2\pi}\log\frac{|x-z^\ast|\,|z|}{|x-z|}$, with $z^\ast$ the
reflection of $z$ across the boundary; one checks
$\sup_x\|G(x,\cdot)\|_{\mathcal M}<\infty$, so (H) holds.

%% file: appendix/C_implementation.tex
\section{Algorithms and efficient implementation}
\label{app:impl}

\subsection{Two-phase greedy A-PIKS}
\label{subsec:alg-two-phase}

\Cref{alg:two-phase} implements the acquisition of
\Cref{subsec:two-phase}. At every step the uncertainties
$\sigma_{\cD}$ and $\sigma_V$ are those of
\Cref{prop:pw-bounds}, evaluated with the current joint covariance
$\widehat\Sig=\SigV[]+\SigDt[]$.

\begin{algorithm}[t]
\caption{Two-phase greedy A-PIKS}
\label{alg:two-phase}
\begin{algorithmic}[1]
\Require Candidate pools $\mathcal{X},\mathcal{Z}\subset\Omega$;
  tolerances $\eta_{\cD},\eta_V>0$; parameters $\lambda,\omega>0$
\Ensure Differential sample $\{z_j\}_{j=1}^{m}$ and value sample
  $\{x_t\}_{t=1}^{n}$
\Statex\textbf{Phase I (differential).}
\State $\SigDt[]\gets 0$;\quad $m\gets 0$
\While{$\max_{z\in\mathcal{Z}}\sigma_{\cD}(z)>\eta_{\cD}$}
  \State $m\gets m+1$
  \State $z_m\in\argmax_{z\in\mathcal{Z}}\sigma_{\cD}(z)$
  \State Query $d_m\gets\cD \ustar(z_m)$
  \State $\SigDt[]\gets
    \SigDt[]+\omega\,\phD(z_m)\otimes\phD(z_m)$
\EndWhile
\State Freeze $\SigDt\gets\SigDt[]$
\Statex\textbf{Phase II (value).}
\State $\SigV[]\gets 0$;\quad $n\gets 0$
\While{$\max_{x\in\mathcal{X}}\sigma_V(x)>\eta_V$}
  \State $n\gets n+1$
  \State $x_n\in\argmax_{x\in\mathcal{X}}\sigma_V(x)$
  \State Query $y_n\gets\ustar(x_n)$
  \State $\SigV[]\gets
    \SigV[]+\phi(x_n)\otimes\phi(x_n)$
\EndWhile
\end{algorithmic}
\end{algorithm}

\subsection{Incremental updates}
\label{subsec:impl-updates}

The greedy criterion only ever needs the residual variances
$\sigma_{t-1}^2(\psi)=\lambda
\ipH{\psi}{(\widehat\Sig_{t-1}+\lambda I)^{-1}\psi}$, which on the
Gram side reduce to evaluations of $(K_t+\lambda I)^{-1}$. Two quantities are
maintained incrementally across greedy steps: the regularised inverse
$G_t=(K_t+\lambda I)^{-1}$ itself (used as a Phase~II preconditioner,
\Cref{rem:direct}), and the array of residual variances
$\{\sigma_t^2(a)\}_{a\in X}$ over the whole candidate pool. The first is updated
by a \emph{bordered} block inversion, the second by a \emph{rank-one downdate};
together they remove one factor of $T$ from the naive cost.

\subsection{Useful lemmas}
\label{subsec:impl-lemmas}

\begin{lemma}[Bordered inverse update]
\label{lem:bordered}
Let $A_{t-1}:=K_{t-1}+\lambda I\succ0$ with inverse $G_{t-1}$. Appending the point
$x_t$ borders the Gram matrix,
\[
  \begin{aligned}
    A_t&:=K_t+\lambda I=
    \begin{pmatrix} A_{t-1} & \mathbf k \\ \mathbf k^\top & c+\lambda\end{pmatrix},\\
    \mathbf k&:=\bigl(k(x_i,x_t)\bigr)_{i<t},
    \qquad c:=k(x_t,x_t).
  \end{aligned}
\]
Set
\[
  \begin{aligned}
    \mathbf w_t&:=G_{t-1}\mathbf k,\\
    s_t&:=(c+\lambda)-\mathbf k^\top\mathbf w_t
    =\lambda+\sigma_{t-1}^2(x_t)>0.
  \end{aligned}
\]
Then
\[
  G_t=A_t^{-1}=
  \begin{pmatrix}
    G_{t-1}+s_t^{-1}\,\mathbf w_t\mathbf w_t^\top & -\,s_t^{-1}\,\mathbf w_t \\[2pt]
    -\,s_t^{-1}\,\mathbf w_t^\top & s_t^{-1}
  \end{pmatrix}.
\]
Forming $\mathbf w_t$ (one matvec) and the outer product
$\mathbf w_t\mathbf w_t^\top$ both cost $\mathcal O(t^2)$; the update is
$\mathcal O(t^2)$ per step.
\end{lemma}
\begin{proof}
Standard $2\times2$ block inversion: for
$\bigl(\begin{smallmatrix}A&b\\b^\top&d\end{smallmatrix}\bigr)$ with Schur
complement $s=d-b^\top A^{-1}b$,
\[
  \begin{gathered}
    \begin{pmatrix}A&b\\b^\top&d\end{pmatrix}^{-1}
    ={}\\[-2pt]
    \begin{pmatrix}
      A^{-1}+s^{-1}A^{-1}bb^\top A^{-1} & -s^{-1}A^{-1}b\\
      -s^{-1}b^\top A^{-1} & s^{-1}
    \end{pmatrix}.
  \end{gathered}
\]
the rank-one Woodbury specialisation $(A+UCV)^{-1}$ applied to the bordered
extension. Taking $A=A_{t-1}$, $b=\mathbf k$, $d=c+\lambda$, $A^{-1}b=\mathbf w_t$
gives the boxed form. Finally
$\mathbf k^\top\mathbf w_t=\mathbf k^\top G_{t-1}\mathbf k
 =k(x_t,x_t)-\sigma_{t-1}^2(x_t)$, so the Schur complement is exactly
$s_t=\lambda+\sigma_{t-1}^2(x_t)$, positive by $A_t\succ0$.
\end{proof}

\begin{lemma}[Rank-one variance downdate]
\label{lem:downdate}
With $\mathbf w_t,s_t$ as in \Cref{lem:bordered}, let $a\in X$ be any candidate and
write its cross-vector against the first $t-1$ selected points as
$\mathbf k'_a:=\bigl(k(a,x_i)\bigr)_{i<t}$. Define the (regularised) posterior
covariance
\[
  g_t(a):=k(a,x_t)-\mathbf k_a'^\top\mathbf w_t=k_{t-1}(a,x_t).
\]
Then, initialising $\sigma_0^2(a)=k(a,a)$,
\[
  \begin{aligned}
    \sigma_t^2(a)&=\sigma_{t-1}^2(a)-\frac{g_t(a)^2}{s_t}\\
    &=\sigma_{t-1}^2(a)
    -\frac{\bigl(k(a,x_t)-\mathbf k_a'^\top\mathbf w_t\bigr)^2}
    {\lambda+\sigma_{t-1}^2(x_t)}.
  \end{aligned}
\]
The vector $\mathbf w_t$ is \emph{shared across all candidates}: computed once per
step ($\mathcal O(t^2)$), the per-candidate work is the inner product
$\mathbf k_a'^\top\mathbf w_t$ ($\mathcal O(t)$) plus an $\mathcal O(1)$ update.
\end{lemma}
\begin{proof}
Split $\mathbf k_a=\bigl(\mathbf k_a';\,k(a,x_t)\bigr)\in\mathbb R^{t}$ and insert the
block form of $G_t$ from \Cref{lem:bordered} into
$\sigma_t^2(a)=k(a,a)-\mathbf k_a^\top G_t\mathbf k_a$:
\[
  \begin{aligned}
    \mathbf k_a^\top G_t\mathbf k_a
    &=\mathbf k_a'^\top\!\bigl(G_{t-1}
      +s_t^{-1}\mathbf w_t\mathbf w_t^\top\bigr)\mathbf k_a'\\
    &\quad{}-2\,s_t^{-1}k(a,x_t)\,\mathbf w_t^\top\mathbf k_a'
      +s_t^{-1}k(a,x_t)^2 .
  \end{aligned}
\]
Using $\mathbf k_a'^\top G_{t-1}\mathbf k_a'=k(a,a)-\sigma_{t-1}^2(a)$, the three
$s_t^{-1}$ terms assemble into a perfect square:
\[
  \begin{aligned}
    \mathbf k_a^\top G_t\mathbf k_a
    &=\bigl(k(a,a)-\sigma_{t-1}^2(a)\bigr)\\
    &\quad{}+s_t^{-1}\bigl(\mathbf w_t^\top\mathbf k_a'-k(a,x_t)\bigr)^2\\
    &=k(a,a)-\sigma_{t-1}^2(a)\\
    &\quad{}+s_t^{-1}g_t(a)^2 .
  \end{aligned}
\]
Subtracting from $k(a,a)$ yields the boxed identity. Symmetry of $g_t$ in
$(a,x_t)$ confirms $g_t(a)=k_{t-1}(a,x_t)$, the posterior covariance given the
first $t-1$ points.
\end{proof}

\begin{lemma}[Normalised vs.\ unnormalised PIKS]
\label{lem:norm-equiv}
The unnormalised objective \eqref{eq:piks-objective} and the normalised objective
\[
  \begin{aligned}
    \hat u=\argmin_{u\in\cH}\;\;&
    \frac1n\sum_{i=1}^n(\ipH{\phi(x_i)}{u}-y_i)^2\\
    &+\frac{\tilde\omega}{m}\sum_{j=1}^m(\ipH{\phD(z_j)}{u}-d_j)^2
    +\tilde\lambda\,\normH{u}^2
  \end{aligned}
\]
yield the \emph{same} estimator under the reparametrisation
\[
  \begin{aligned}
    \omega&=\tilde\omega\,\tfrac nm,\\
    \lambda&=\tilde\lambda\,n.
  \end{aligned}
\]
The dual coefficients transform by the diagonal scaling
$J=\mathrm{diag}(n^{-1}I_n,\;\tfrac{\tilde\omega}{m}\omega^{-1}I_m)$ applied to
the right-hand side $(y,d)$.
\end{lemma}
\begin{proof}
Multiply the normalised objective by $n$: the value block keeps unit weight, the
physics block acquires weight $\tilde\omega\,n/m=\omega$, and the ridge term
becomes $\tilde\lambda n\,\normH{u}^2=\lambda\normH{u}^2$. Two ridge problems
with identical data terms and identical regularisation have the same minimiser,
and the dual solution $(\alpha,\beta)=(K+\lambda I)^{-1}(y,d)$ inherits the
stated diagonal scaling.
\end{proof}

This lemma justifies working with the unnormalised PIKS throughout
Appendix~\ref{app:proofs} and reading off normalised rates at the end
(\Cref{subsec:bounding-gains}).

\subsection{Efficient greedy PIKS}
\label{subsec:efficient-piks}

\Cref{alg:efficient-piks} maintains $G_t$ by \Cref{lem:bordered} and the
uncertainty array by \Cref{lem:downdate}. Selecting
$x_t=\argmax_a\sigma_{t-1}(a)$ needs no per-candidate quadratic form: the
array is already current from the previous downdate. Recomputing each
$\sigma_{t-1}^2(a)=k(a,a)-\kappa_{a,t-1}^\top G_{t-1}\kappa_{a,t-1}$ from
scratch would cost $\mathcal O(t^2)$ per candidate.

\begin{algorithm}[t]
\caption{Efficient uncertainty sampling (one phase)}
\label{alg:efficient-piks}
\begin{algorithmic}[1]
\Require Candidate pool $X\subset\Omega$, kernel $k$, ridge $\lambda>0$,
  threshold $\eta>0$, initial state $(G_{\mathrm{init}},\sigma^2_{\mathrm{init}})$ with $t_0$ previous observations
\State $\sigma^2(a)\gets\sigma^2_{\mathrm{init}}(a)$ for all $a\in X$
\State $G_{t_0}\gets G_{\mathrm{init}}$;\quad $t\gets t_0$
\While{$\max_{a\in X}\sigma(a)>\eta$}
  \State $t\gets t+1$
  \State $x_t\gets\argmax_{a\in X}\sigma(a)$
  \State $\kappa_t\gets\bigl(k(x_i,x_t)\bigr)_{i<t}$;\quad
         $w_t\gets G_{t-1}\kappa_t$;\quad
         $s_t\gets\lambda+\sigma^2(x_t)$
  \State Update $G_{t-1}\to G_t$ by \Cref{lem:bordered}
  \ForAll{$a\in X$}
     \State $\kappa_{a,t-1}\gets\bigl(k(a,x_i)\bigr)_{i<t}$;\quad
            $g_t(a)\gets k(a,x_t)-\kappa_{a,t-1}^\top w_t$
     \State $\sigma^2(a)\gets\sigma^2(a)-g_t(a)^2/s_t$
  \EndFor
\EndWhile
\State \Return $\{x_i\}_{i=1}^{t}$ and $G_t$
\end{algorithmic}
\end{algorithm}

\begin{remark}[Physics weight and warm start]
\label{rem:alg-weight-warm}
\emph{Phase~I} runs \Cref{alg:efficient-piks} from the empty state
($t_0=0$, $G_{\mathrm{init}}=[\,]$) on the weighted kernel $\omega\,\cD_1\cD_2k$, so that the
Schur complement reads $s_t=\lambda+\omega\sigma^2_{\cD,t-1}(z_t)$ and the array
maintains $\omega\sigma_{\cD}^2$; the stopping test is therefore
$\max_z\omega\sigma_{\cD}^2(z)\le\omega\eta_{\cD}^2$. Equivalently, one may use the ridge
$\lambda/\omega$ and rescale $G_m\leftarrow\omega^{-1}G_m$.
\emph{Phase~II} must start from the state left by Phase~I:
\[
  G_{\mathrm{init}}=G_m,\qquad
  \sigma^2_{\mathrm{init}}(a)=k(a,a)-(\kappa^{\cD}_{a,m})^\top G_m\,\kappa^{\cD}_{a,m},\qquad
  \kappa^{\cD}_{a,m}=\bigl(\sqrt\omega\,\cD_1k(z_j,a)\bigr)_{j\le m},
\]
with $t_0=m$, so that the cross-covariance vectors $\kappa_{a,t-1}$ of
\Cref{alg:efficient-piks} have size $m+t-1$ and stack the physics and value
observations. Our implementation follows exactly these conventions.
\end{remark}

\begin{proposition}[Complexity]
\label{prop:complexity}
Running \Cref{alg:efficient-piks} for $T$ accepted steps costs
\[
  \mathcal O(T^2|X|)\ \text{time},\qquad
  \mathcal O(T^2+|X|)\ \text{memory}.
\]
\end{proposition}
\begin{proof}
At step $t$: the selection scan is $\mathcal O(|X|)$; forming $\mathbf w_t$ and the
bordered update of $G_t$ are $\mathcal O(t^2)$ (\Cref{lem:bordered}); the variance
downdate scans the pool at $\mathcal O(t)$ per candidate (one inner product
$\mathbf k_a'^\top\mathbf w_t$), i.e.\ $\mathcal O(|X|\,t)$
(\Cref{lem:downdate}). The step cost is therefore
$\mathcal O\!\bigl(|X|\,t+t^2\bigr)$. Summing,
\[
  \sum_{t=1}^{T}\mathcal O(|X|\,t)=\mathcal O(|X|T^2),
  \qquad
  \sum_{t=1}^{T}\mathcal O(t^2)=\mathcal O(T^3),
\]
and in the acquisition regime $|X|\gg T$ the downdate scan dominates, giving
$\mathcal O(|X|T^2)$. Memory: $G_t$ occupies $\mathcal O(t^2)$, peaking at
$\mathcal O(T^2)$, and the variance array occupies $\mathcal O(|X|)$; cross-vectors
$\mathbf k_a'$ are reused within a step and need not be stored, so total memory is
$\mathcal O(T^2+|X|)$.
\end{proof}

\begin{remark}[Comparison with direct solves]
\label{rem:direct}
Two distinct savings are needed to reach $\mathcal O(T^2|X|)$.
\begin{enumerate}[label=(\roman*)]
  \item Recomputing $(K_t+\lambda I)^{-1}$ from scratch costs
$\mathcal O(t^3)$, i.e.\ $\mathcal O(T^4)$ overall; the bordered update of
\Cref{lem:bordered} removes one factor of $T$.
  \item Recomputing each candidate uncertainty as a fresh quadratic form
costs $\mathcal O(t^2)$ per candidate, i.e.\ $\mathcal O(|X|T^3)$ for the
scans alone; the rank-one downdate of \Cref{lem:downdate}, which shares the
single matvec $w_t$ across the pool, removes the second factor of $T$.
Both phases of two-phase A-PIKS reuse the same routine; Phase~II is
initialised with the frozen Phase~I inverse as preconditioner, which is the
$G_t$ returned by Phase~I.
\end{enumerate}
\end{remark}

\begin{remark}[Cholesky variant]
\label{rem:cholesky}
If $G_t$ is not needed downstream, one may drop it entirely: the same recursion
is the pivoted Cholesky factorisation of $K+\lambda I$, with columns
$\ell_t(a)=g_t(a)/\sqrt{s_t}\in\mathbb R^{|X|}$ and
$\sigma_t^2(a)=\sigma_{t-1}^2(a)-\ell_t(a)^2$. Storing the columns
$\{\ell_s\}_{s\le t}$ gives $g_t(a)=k(a,x_t)-\sum_{r<t}\ell_r(a)\ell_r(x_t)$ in
$\mathcal O(t)$ per candidate, for $\mathcal O(|X|T^2)$ time and $\mathcal O(|X|T)$
memory --- preferable to \Cref{prop:complexity} when $T^2\gg|X|$, but it forgoes
the explicit inverse used as the Phase~II preconditioner.
\end{remark}

\subsection{Maximising the acquisition: grid versus continuous optimisation}
\label{subsec:acquisition}

Each greedy step solves
\[
  x_t=\argmax_{a\in\Omega}\ \alpha_{t-1}(a),
  \qquad \Omega\subseteq\R^d,
\]
where the acquisition $\alpha_{t-1}$ is built on the maintained uncertainty
$\sigma_{t-1}^2(a)=k(a,a)-\mathbf k_a'^\top G_{t-1}\mathbf k_a'$
(\Cref{lem:downdate}). Two families of methods compete: the \emph{grid search}
adopted in \Cref{alg:efficient-piks}, and the \emph{continuous optimisation} of
$a\mapsto\alpha_{t-1}(a)$ over $\Omega$.

\paragraph{Grid search (the choice retained).}
We fix a finite pool $X\subset\Omega$ and sweep
\[
  x_t=\argmax_{a\in X}\alpha_{t-1}(a).
\] Beyond trivial parallelisation and direct
compatibility with the $\mathcal O(t)$-per-candidate downdate
(\Cref{lem:downdate}), the decisive asset is the \emph{flexibility of the
acquisition}: $\alpha_{t-1}$ may be an arbitrary functional of the uncertainty
and of a sampling cost $c:\Omega\to\R_{>0}$, with no regularity or convexity
assumption whatsoever. Typically,
\[
  \begin{aligned}
    \alpha_{t-1}(a)&=\sigma_{t-1}^2(a)-\tau\,c(a)
    &&\text{(additive penalty)},\\
    \alpha_{t-1}(a)&=\frac{\sigma_{t-1}(a)}{c(a)}
    &&\text{(gain per unit cost)},
  \end{aligned}
\]
or else $\max_{a\in X}\sigma_{t-1}(a)$ subject to a hard constraint $c(a)\le B$,
enforced by simply masking the pool. None of these variants requires $c$ to be
differentiable; $c$ may be a cost table, a feasibility indicator, a combinatorial
object. The price is the curse of dimensionality: at resolution $N$ per axis,
$|X|=N^d$, and the per-step cost $\mathcal O(|X|\,t)$ becomes prohibitive as soon
as $d\gtrsim4$.

\paragraph{Continuous optimisation.}
When $\sigma_{t-1}^2$ is smooth, one may maximise directly over $\Omega$ by a
first- or second-order method. The gradient is computed by reusing the
\emph{same} matrix--vector product as the variance.

\begin{lemma}[Gradient and critical points of the uncertainty]
\label{lem:acq-grad}
Let $k$ be differentiable. For $a\in\Omega$, write $\mathbf
k_a'=(k(a,x_i))_{i<t}$, the kriging weights $\mathbf m_a:=G_{t-1}\mathbf k_a'$,
and the Jacobian $J_a:=\bigl(\nabla_a k(a,x_i)^\top\bigr)_{i<t}\in\R^{(t-1)\times
d}$. Then
\[
  \nabla_a\sigma_{t-1}^2(a)=\nabla_a k(a,a)-2\,J_a^\top\mathbf m_a.
\]
For a stationary kernel ($k(a,a)$ constant), $\nabla_a k(a,a)=0$ and the critical
points satisfy
\[
  J_a^\top\mathbf m_a=\sum_{i<t}[\mathbf m_a]_i\,\nabla_a k(a,x_i)=0.
\]
Value and gradient share the single matvec $\mathbf m_a$ ($\mathcal O(t^2)$); the
assembly of $J_a^\top\mathbf m_a$ adds $\mathcal O(td)$.
\end{lemma}
\begin{proof}
$\sigma_{t-1}^2(a)=k(a,a)-q(a)$ with $q(a)=\mathbf k_a'^\top G_{t-1}\mathbf k_a'$.
Column $j$ of $J_a$ is $\partial_{a_j}\mathbf k_a'$, hence $\nabla q=2J_a^\top
G_{t-1}\mathbf k_a'=2J_a^\top\mathbf m_a$ by symmetry of $G_{t-1}$. We optimise
$\sigma_{t-1}^2$ (smooth everywhere) rather than $\sigma_{t-1}$, whose gradient
$\nabla\sigma_{t-1}^2/(2\sigma_{t-1})$ is singular at already-selected points
where $\sigma_{t-1}=0$.
\end{proof}

\begin{remark}[Gaussian case: a transcendental fixed point]
\label{rem:gauss-fixedpoint}
For $k(a,x_i)=\exp(-\|a-x_i\|^2/2\ell^2)$, $\nabla_a
k(a,x_i)=-\ell^{-2}(a-x_i)k(a,x_i)$ and the critical-point equation becomes the
weighted barycentre
\[
  a=\frac{\sum_{i<t}[\mathbf m_a]_i\,k(a,x_i)\,x_i}
         {\sum_{i<t}[\mathbf m_a]_i\,k(a,x_i)} .
\]
The right-hand side depends on $a$: the equation is transcendental, with no
closed form. The ``direct solution of the critical-point equation'' thus reduces
to an iterative scheme (fixed point, Newton, or L-BFGS on $-\sigma_{t-1}^2$).
\end{remark}

\begin{remark}[Non-concavity and multimodality]
\label{rem:nonconcave}
The Hessian reads
\[
  \begin{aligned}
    \nabla_a^2\sigma_{t-1}^2(a)
    &=\nabla_a^2 k(a,a)-2\,J_a^\top G_{t-1}J_a\\
    &\quad{}-2\sum_{i<t}[\mathbf m_a]_i\,\nabla_a^2 k(a,x_i).
  \end{aligned}
\]
The term $-2J_a^\top G_{t-1}J_a\preceq0$ pushes towards concavity, but the
tensorial term is sign-indefinite: $\sigma_{t-1}^2$ is generically multimodal,
with a local maximum ``between'' each cluster of already-selected points. Plain
gradient ascent converges to a \emph{local} maximum; multiple restarts are
indispensable to target the global one.
\end{remark}

\begin{remark}[The one regime with a closed form: the linear kernel]
\label{rem:linear-closed}
For $k(a,b)=a^\top b$, set $X_{<t}\in\R^{(t-1)\times d}$ (rows $x_i^\top$), so
that $\mathbf k_a'=X_{<t}\,a$ and
\[
  \begin{aligned}
    \sigma_{t-1}^2(a)&=a^\top\bigl(I-X_{<t}^\top G_{t-1}X_{<t}\bigr)a,\\
    I-X_{<t}^\top G_{t-1}X_{<t}
    &=V\,\mathrm{diag}\!\Big(\tfrac{\lambda}{s_i^2+\lambda}\Big)V^\top,
  \end{aligned}
\]
where $X_{<t}=USV^\top$ is the SVD. The uncertainty is a \emph{convex} quadratic
form (eigenvalues $\lambda/(s_i^2+\lambda)\in(0,1]$): its maximum over $\Omega$ is
attained at the boundary, and the most uncertain direction is the singular
vector of smallest $s_i$, i.e.\ the least-explored direction. On the ball it is a
Rayleigh quotient (dominant eigenvector); on a box, a quadratic program with
vertex solution. This is the only common case where solving the critical-point
equation genuinely yields a closed form; polynomial kernels reduce to it by
feature lifting.
\end{remark}

\paragraph{Trade-off and recommendation.}
The per-step cost contrasts $\mathcal O(|X|\,t)=\mathcal O(N^d t)$ (grid) with
$\mathcal O\!\bigl(R\,I\,(t^2+td)\bigr)$ (continuous optimisation, $R$ restarts,
$I$ iterations): the grid wins in low dimension and for non-smooth costs,
continuous optimisation as soon as $N^d\gg R\,I\,t$, i.e.\ in moderate-to-high
dimension. A \emph{hybrid} combines the strengths: a coarse grid to seed, then
local polishing by \Cref{lem:acq-grad} (Newton/L-BFGS). A \emph{differentiable}
cost remains admissible in continuous mode via
$\nabla_a\alpha_{t-1}=\nabla_a\sigma_{t-1}^2-\tau\nabla c$; only non-smooth,
black-box or combinatorial costs strictly mandate the grid.

\begin{remark}[Tension with the incremental downdate]
\label{rem:downdate-tension}
The $\mathcal O(t)$-per-candidate gain of \Cref{lem:downdate} rests on
maintaining the array $\{\sigma_t^2(a)\}_{a\in X}$ over a \emph{fixed} pool across
steps. Continuous optimisation queries \emph{new} points at each step, on which
no variance has been pre-maintained: the inter-step amortisation is lost, and
each acquisition evaluation reverts to a fresh quadratic form at $\mathcal
O(t^2)$ (or a triangular solve $\mathcal O(t^2)$ via the Cholesky factor of
$K_{t-1}+\lambda I$). Value and gradient do, however, share the single matvec
$\mathbf m_a$ (\Cref{lem:acq-grad}). The grid/continuous choice is therefore also
a trade-off between downdate amortisation ($|X|$ small) and dodging the curse of
dimensionality ($d$ large).
\end{remark}

%% file: appendix/D_additional_figures.tex
\section{Additional figures}
\label{app:add_figs}

\paragraph{Complexity experiment.}
\Cref{fig:complexity_A_B_C} compares the three implementations of
\Cref{subsec:efficient-implementation} on a fixed candidate pool.

\paragraph{Forking trajectories.}
\Cref{fig:fork-decay,fig:fork-error} show Phase~II trajectories forked
from a shared physics prefix at different budgets $m$.

\addtocounter{figure}{1}
\begin{figure}[htbp]
\centering
\includegraphics[width=0.5\linewidth]{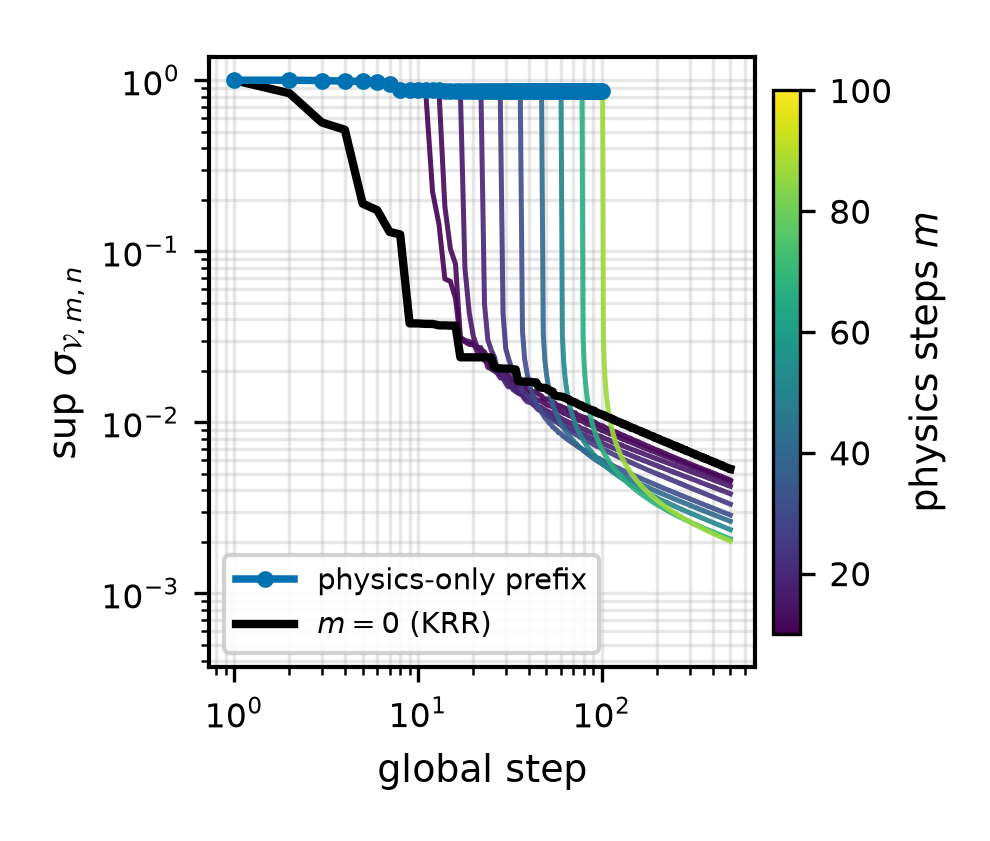}
\caption{Forking Phase~II trajectories of $\bar\sigma_V$.
  Blue: physics-only prefix; colours: value phase forked at budget $m$;
  black: $m=0$ (KRR). Decay is fast because $\Ker\cD$ is
  finite-dimensional (constants, $d_0=0$; setting of \Cref{subsec:num-1d}).}
\label{fig:fork-decay}
\end{figure}

\begin{figure}[htbp]
\centering
\includegraphics[width=0.5\linewidth]{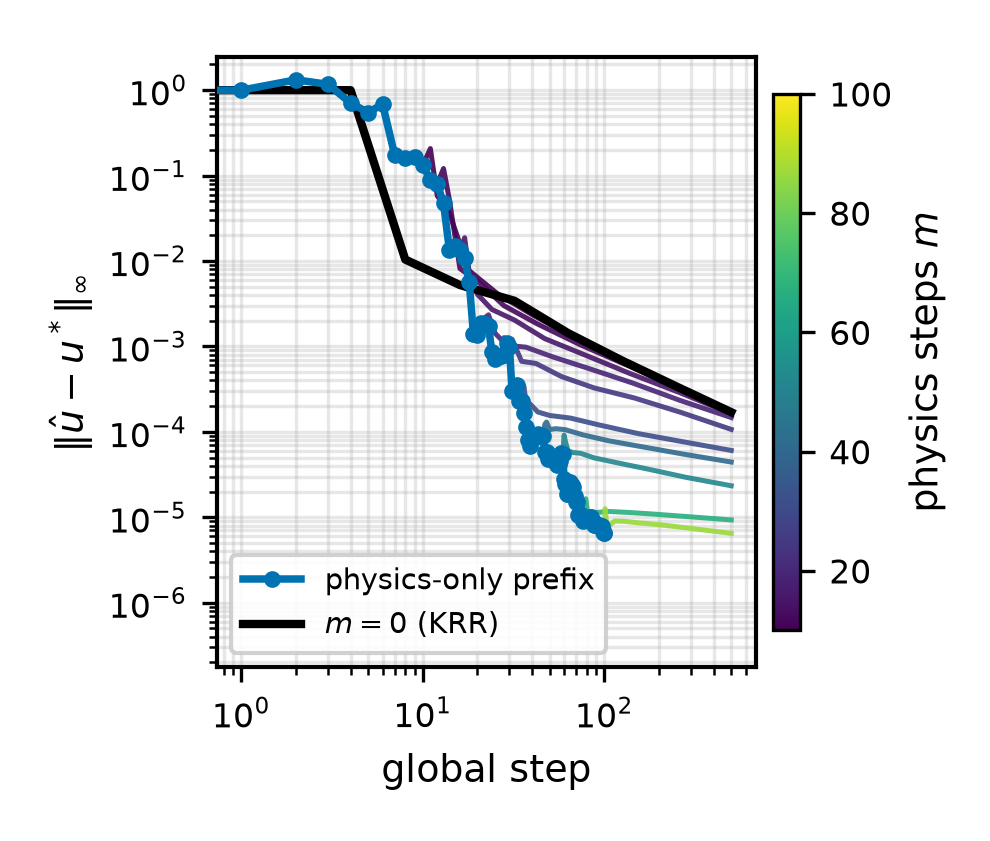}
\caption{Same construction for $\|\uhat-\ustar\|_\infty$.
  Physics-assisted forks settle below the $m=0$ baseline; unlike
  $\sigma$, the realised error is not monotone.}
\label{fig:fork-error}
\end{figure}

\begin{figure*}[t]
\centering
\includegraphics[width=\textwidth]{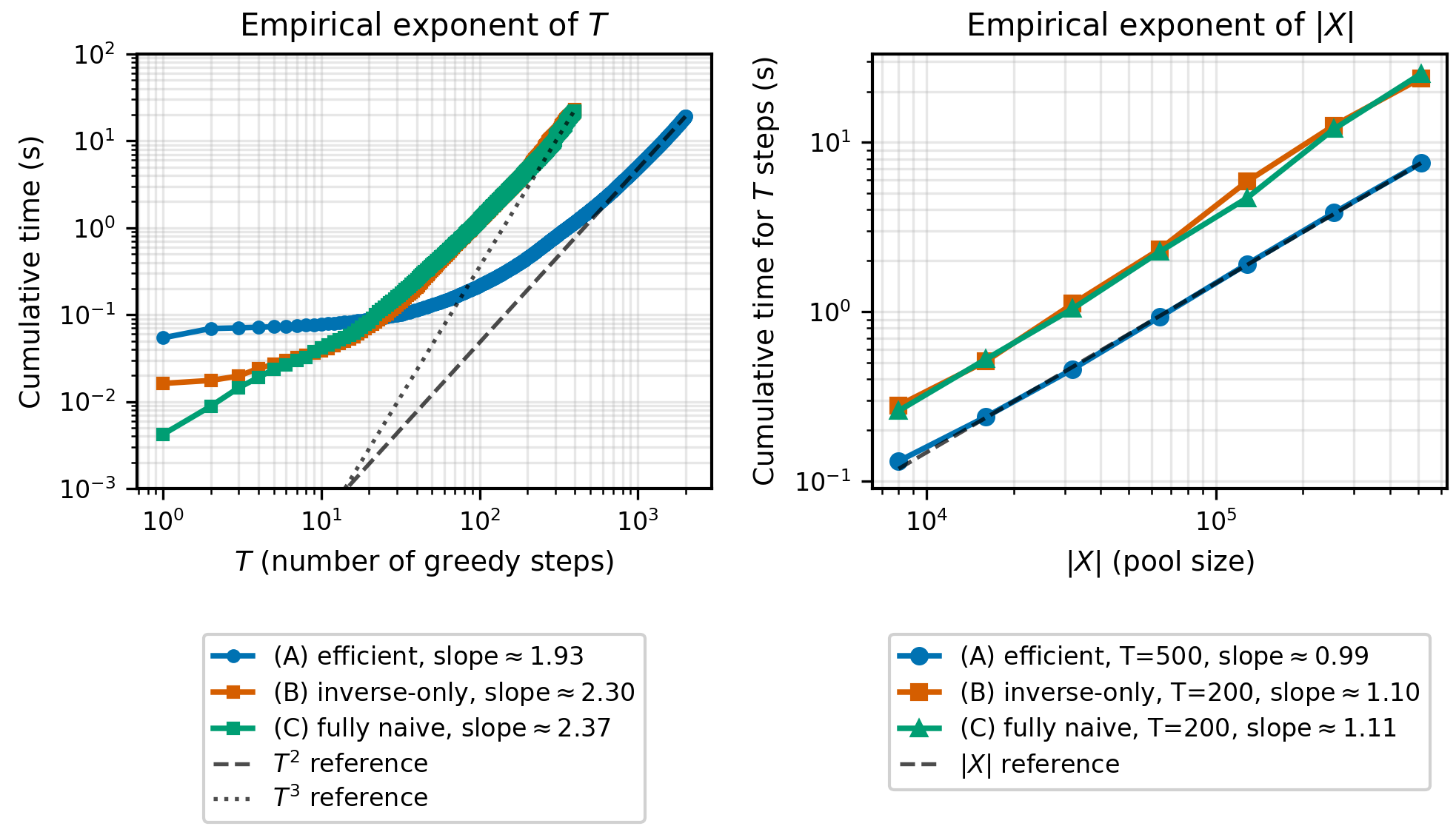}
\setcounter{figure}{\numexpr\value{figure}-3\relax}%
\caption{
Empirical wall-clock time of the three greedy implementations:
efficient, hybrid (inverse only), and naive.
\textbf{Left:} cumulative time vs.\ $T$ at $|X|=10^5$.
\textbf{Right:} total time vs.\ $|X|$ at fixed $T$
($T=500$ for efficient, $T=200$ otherwise).
}
\label{fig:complexity_A_B_C}
\setcounter{figure}{\numexpr\value{figure}+2\relax}%
\end{figure*}

\begin{figure*}[t]
\centering
\includegraphics[width=\dimexpr\textwidth-6pt\relax]{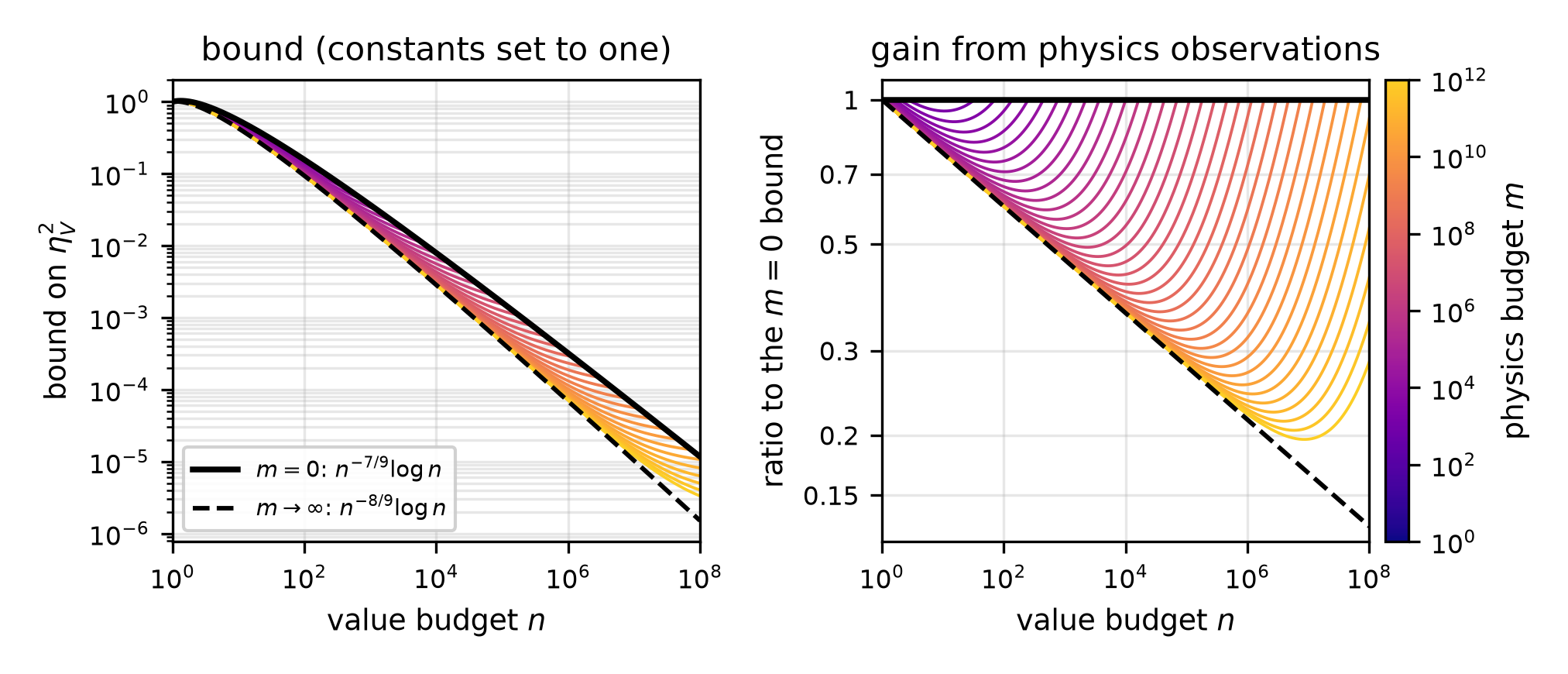}
\caption{Bound of \Cref{cor:torus} in the setting of \Cref{subsec:num-2d}
  ($d=2$, $d_0=1$, $s=4.5$, hence $\alpha_{\Ker}=1/9$ and $\alpha_{\cD}=2/5$), with all
  constants set to one and $\log t$ replaced by $1+\log t$. Left: the envelope
  $\min\{n^{-7/9}\log n,\;n^{-8/9}\log n+m^{-3/5}\log m\}$ for physics budgets $m$ from
  $1$ to $10^{12}$, where $n^{-7/9}\log n$ is the value-only bound ($m=0$, exponent
  $d/(2s)=2/9$); solid black: $m=0$; dashed: $m\to\infty$. Right: the same curves
  divided by the $m=0$ bound. Each physics budget improves the bound up to a value
  budget at which $m^{-3/5}\log m$ becomes comparable to $n^{-8/9}\log n$; beyond it,
  the gain vanishes and the bound saturates, as observed empirically in
  \Cref{fig:torus-2d-decay}. This illustrates the upper bound only.}
\label{fig:torus-2d-bound}
\end{figure*}

%% file: appendix/E_baselines.tex
\section{Comparison with non-adaptive designs}
\label{app:baselines}

To isolate the effect of the selection rule, we compare A-PIKS with non-adaptive
designs at identical budgets $(m,n)$, in the 2D torus setting of
\Cref{subsec:num-2d} ($\cD=\partial_x^2$, $\lambda=10^{-4}$), where $\Ker\cD$ is
infinite-dimensional.

\paragraph{Protocol.}
The designs are: A-PIKS on a $40\times40$ candidate grid; regular grids; scrambled
Sobol and i.i.d.\ uniform points (10 seeds each); two ablations in which only one
phase is greedy; two joint greedy rules taking, for $n+m$ steps, a single argmax
over both types of observations, of the raw uncertainty (unweighted) or of the
relative uncertainty $\sigma_t^2/\sigma_0^2$ (normalised); and greedy KRR with $n$
or $n+m$ values. We report the certificate $\sup_x\sigma_V(x)$ and the realised
error $\sup_x|\uhat(x)-\ustar(x)|$ for 20 common random targets of unit RKHS norm,
on a $53\times53$ evaluation grid disjoint from the candidates. The full study,
including a 1D comparison, is in the notebook \texttt{greedy\_piks\_baselines}.

\begin{table*}[t]
\centering
\small
\input{plots/baselines/baselines_table.tex}
\caption{Certificate $\sup_x\sigma_V(x)$ in the 2D torus setting, for budgets
$(m,n)$; median over 10 seeds for randomised designs. Bold: best design, excluding
KRR with $n+m$ value observations, which uses more value observations.}
\label{tab:baselines-2d}
\end{table*}

\begin{figure*}[t]
\centering
\begin{minipage}[t]{0.48\textwidth}
\centering
\includegraphics[width=\linewidth]{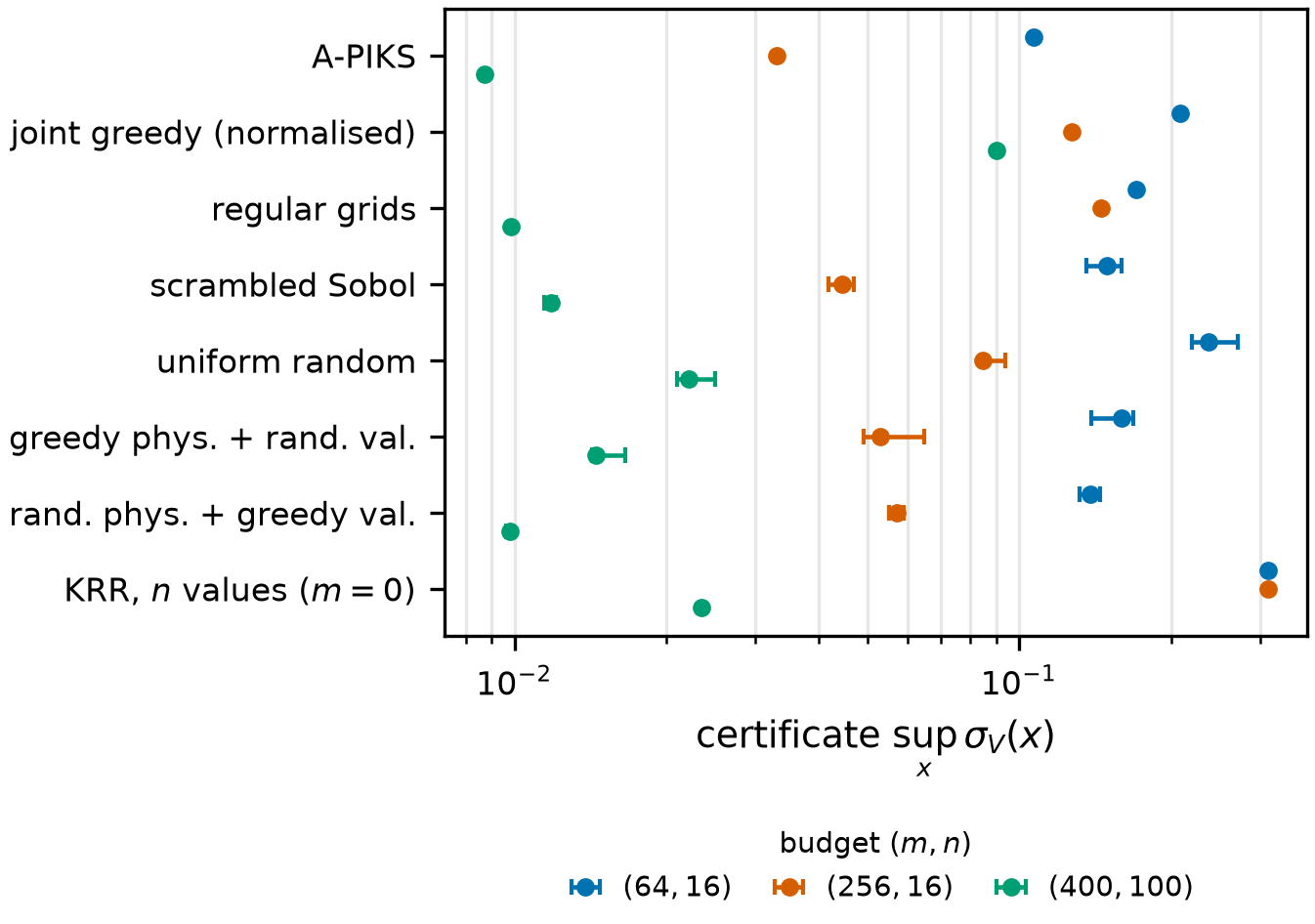}
\end{minipage}\hfill
\begin{minipage}[t]{0.48\textwidth}
\centering
\includegraphics[width=\linewidth]{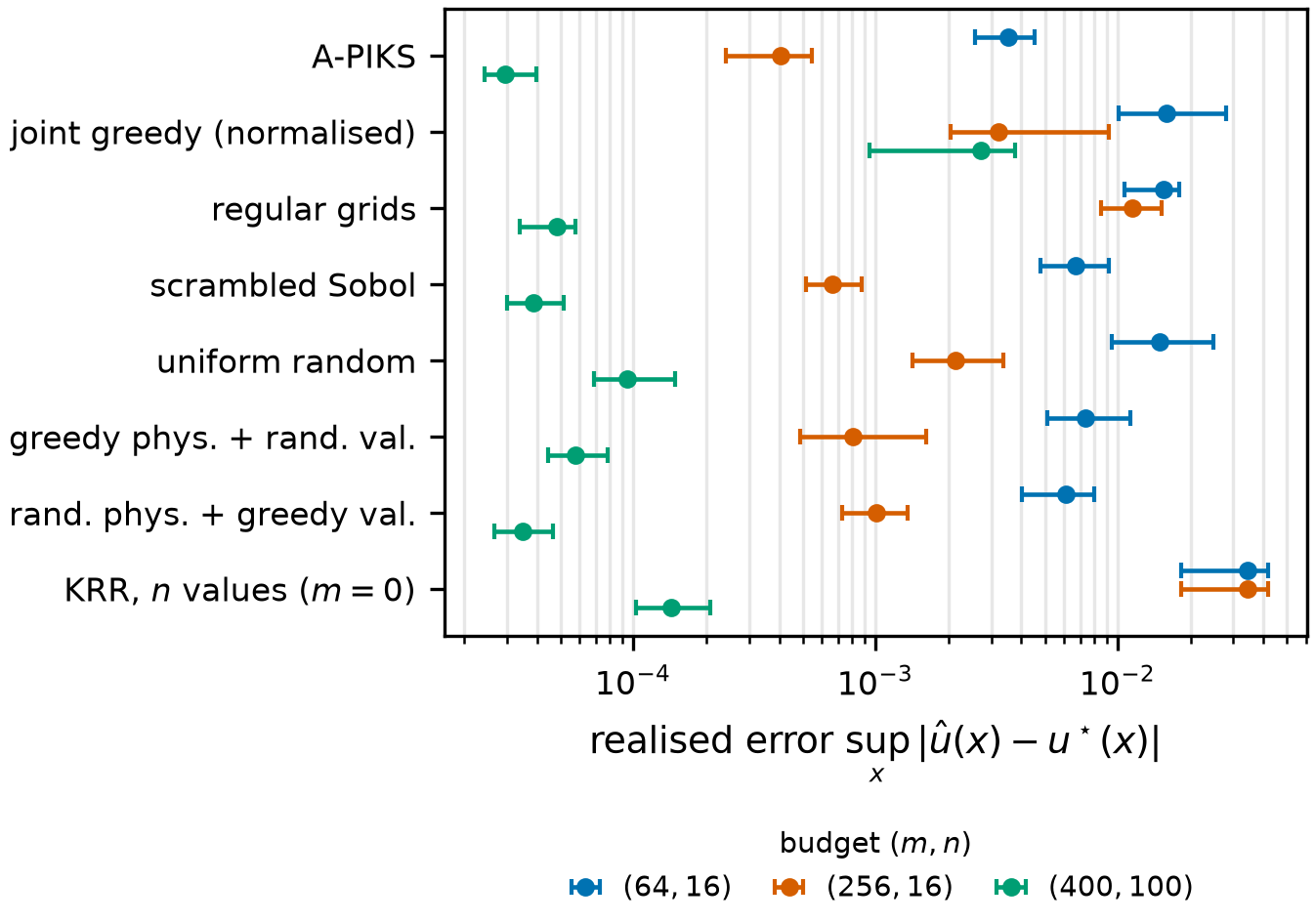}
\end{minipage}
\caption{Comparison of designs in the 2D torus setting, for three budgets
$(m,n)$. Left: certificate $\sup_x\sigma_V(x)$; points are medians and bars
interquartile ranges over 10 seeds (deterministic designs have none). Right:
realised error $\sup_x|\uhat(x)-\ustar(x)|$ on the same 20 targets; points are
medians and bars interquartile ranges over the targets (and seeds).}
\label{fig:baselines-2d}
\end{figure*}

\paragraph{Results.}
A-PIKS gives the smallest certificate in every budget, 1.1 to 4.4 times smaller
than regular grids and below the lower quartile of every randomised design
(\Cref{tab:baselines-2d}, \Cref{fig:baselines-2d}). It also has the smallest median
realised error, and beats regular grids on 95 to 100\% of the targets and Sobol
points on 85 to 94\%. The reason is geometric: $\Ker\cD$ consists of the functions
of $y$ alone, and A-PIKS places its values at almost all distinct $y$-coordinates
(15 out of 16, 35 out of 64), whereas a $k\times k$ grid offers only $k$; at
$(m,n)=(256,16)$, its median realised error is about 28 times smaller than with
grids. In 1D (\Cref{subsec:num-1d}), where a regular grid is close to optimal,
A-PIKS performs on par with it.

\paragraph{Discussion.}
Both joint greedy rules select almost only differential observations (at most 6
values) and are far worse than A-PIKS: even normalised, a joint rule balances the
two types of observations, not the value uncertainty that A-PIKS targets in
Phase~II. At equal \emph{number} of observations, KRR with $n+m$ values does better
than A-PIKS, since a value informs both $\Ker\cD$ and its complement; the benefit
of differential observations lies in their \emph{cost} (\Cref{rem:budget}). More
generally, the interest of the active method is less to beat well-chosen designs
on homogeneous benchmarks than its flexibility, in settings without a natural
non-adaptive design: non-homogeneous acquisition costs~\citep{brogat2025safely},
complex geometries, spaces that evolve with time or a
parameter~\citep{haasdonk2026kernel}, and unknown budgets, since greedy designs are
nested and certified at every step.

%% file: plots/baselines/baselines_table.tex
\begin{tabular}{lccccc}
\toprule
Design & $(64,16)$ & $(100,25)$ & $(256,16)$ & $(256,64)$ & $(400,100)$ \\
\midrule
A-PIKS & \textbf{0.1071} & \textbf{0.0524} & \textbf{0.0331} & \textbf{0.0124} & \textbf{0.0087} \\
regular grids & 0.1706 & 0.0888 & 0.1450 & 0.0201 & 0.0098 \\
scrambled Sobol & 0.1492 & 0.0857 & 0.0445 & 0.0199 & 0.0118 \\
uniform random & 0.2369 & 0.1317 & 0.0846 & 0.0377 & 0.0222 \\
greedy physics + random values & 0.1598 & 0.0913 & 0.0530 & 0.0224 & 0.0145 \\
random physics + greedy values & 0.1382 & 0.0689 & 0.0573 & 0.0161 & 0.0098 \\
joint greedy (unweighted) & 0.8703 & 0.8672 & 0.4675 & 0.4674 & 0.1447 \\
joint greedy (normalised) & 0.2082 & 0.1805 & 0.1274 & 0.1267 & 0.0902 \\
\midrule
KRR, $n$ values ($m=0$) & 0.3110 & 0.1898 & 0.3110 & 0.0483 & 0.0235 \\
KRR, $n+m$ values & 0.0313 & 0.0178 & 0.0090 & 0.0083 & 0.0065 \\
\bottomrule
\end{tabular}